%% file: main.tex
\documentclass[10pt,twocolumn,letterpaper]{article}

\usepackage{wacv}              
\usepackage[accsupp]{axessibility}
\input{preamble}

\usepackage{booktabs}
\usepackage{tabularx}
\usepackage{array}

\definecolor{wacvblue}{rgb}{0.21,0.49,0.74}
\usepackage[pagebackref,breaklinks,colorlinks,allcolors=wacvblue]{hyperref}

\def\wacvPaperID{} 
\def\confName{WACV}
\def\confYear{2027}

\title{SynthForest: A Multi-Task Synthetic Dataset for Real-World Forest Vision}

\author{
Iaroslava Novoselova$^{1,2}$ \qquad
Jian Song$^{1,3}$ \qquad
Naoto Yokoya$^{1,3}$\\[0.5em]
$^{1}$RIKEN AIP, Japan \qquad
$^{2}$ETH Z\"urich, Switzerland \qquad
$^{3}$The University of Tokyo, Japan\\
{\tt\small inovoselova@ethz.ch, \{jian.song, naoto.yokoya\}@riken.jp}
}

\begin{document}
\maketitle

{\makeatletter\def\@thefnmark{}\makeatother
\footnotetext{\copyright~2027 IEEE. Personal use of this material is permitted.
Permission from IEEE must be obtained for all other uses, in any current or
future media, including reprinting/republishing this material for advertising
or promotional purposes, creating new collective works, for resale or
redistribution to servers or lists, or reuse of any copyrighted component of
this work in other works.}}

\input{sec/0_abstract}   
\input{sec/1_intro}

\input{sec/2_related-work}

\input{sec/3_dataset}

\input{sec/4_methods}
\input{sec/5_experiments}

\input{sec/6_results}

\input{sec/7_discussion}
\input{sec/8_acknowledgments}
{
    \small
    \bibliographystyle{ieeenat_fullname}
    \bibliography{main}
}

\clearpage
\appendix
\setcounter{section}{0}
\setcounter{table}{0}
\setcounter{figure}{0}
\renewcommand{\thesection}{S\arabic{section}}
\renewcommand{\thetable}{S\arabic{table}}
\renewcommand{\thefigure}{S\arabic{figure}}

\onecolumn   
\begin{center} 
  {\Large\bf Supplementary Material}
\end{center}

\input{sec/9_supplements}

\end{document}

%% file: preamble.tex
\usepackage{multirow}

%% file: sec/0_abstract.tex
\begin{abstract}
Fine-grained forest mapping requires supervision for complementary aspects of canopy structure, yet real annotations remain fragmented across regions, sensors, resolutions, and annotation types. We introduce \textbf{SynthForest}, a procedurally generated dataset of overhead forest imagery with spatially aligned RGB, canopy-height maps, tree-instance masks, and bounding boxes derived from 3D scene geometry. We evaluate SynthForest on canopy-height estimation and tree-crown delineation across 12 heterogeneous real-world benchmarks. Models supervised with synthetic annotations transfer broadly to real imagery: for canopy height, Syn-20 outperforms the SynRS3D-based RS3DAda model on 10 of 12 dataset--metric comparisons and a real NEON-trained baseline on France and Virtual Shizuoka. The aligned annotation modalities also provide complementary supervision, with synthetic-trained height features improving crown detection. Unlabeled real imagery further improves detection transfer, while synthetic pretraining substantially reduces real-label requirements: with only $15\%$ of BAMForests labels, the pretrained model recovers $99.2\%$ of full-data real-only in-domain performance and $98.1\%$ cross-domain performance. SynthForest thus provides a scalable source of structured supervision for transferable forest vision and low-data adaptation. Code and data are available at \url{https://github.com/iaroslavanovoselova/SynthForest}.
\end{abstract}

%% file: sec/1_intro.tex
\section{Introduction}
\label{sec:intro}

\begin{figure}[t]
    \centering
    \includegraphics[width=\columnwidth]{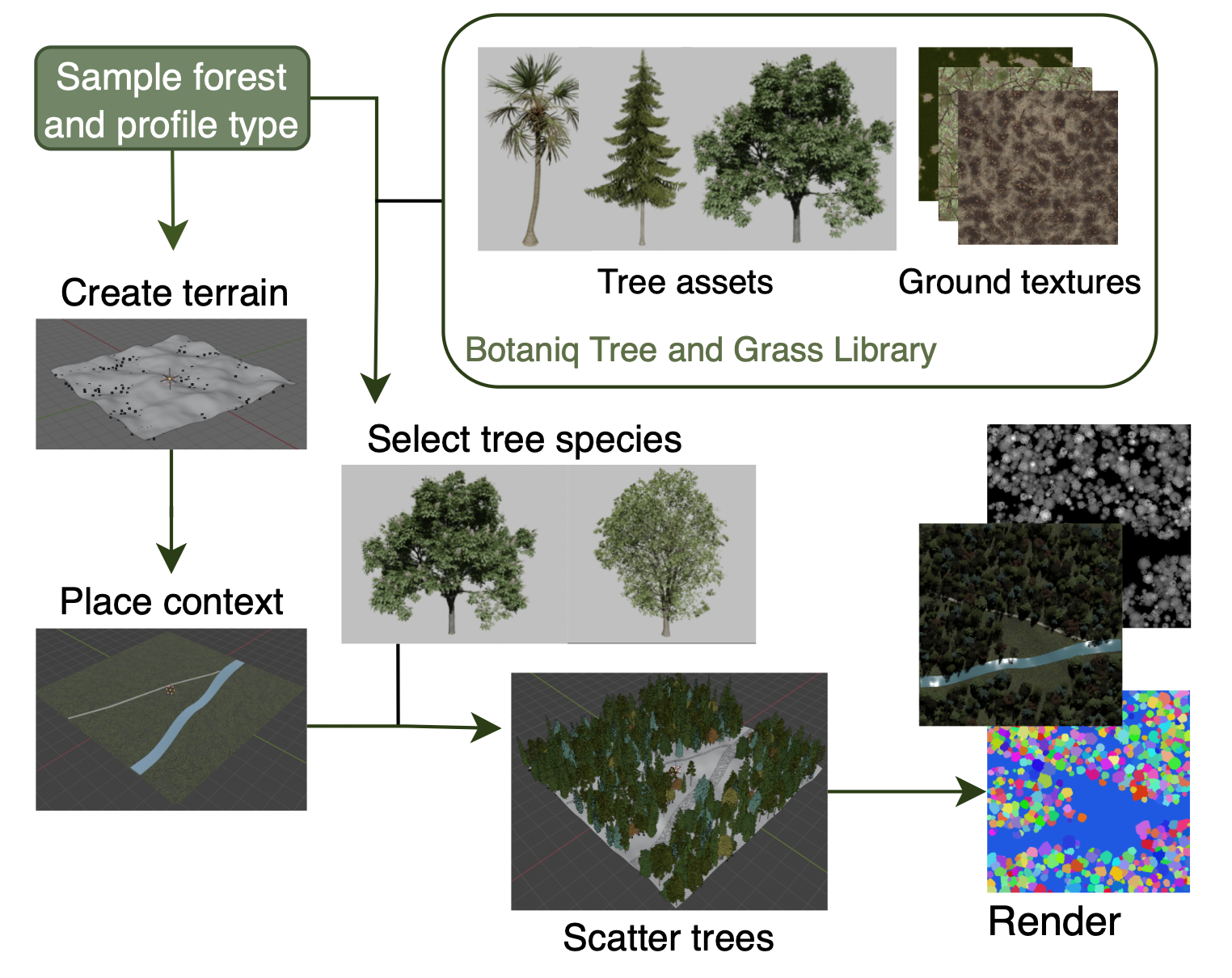}
    \caption{SynthForest generation workflow. Sampled forest and structural priors determine terrain, context, species composition, and tree placement; rendering produces aligned RGB and geometry-derived annotations.}
    \label{fig:generation_workflow}
\end{figure}

Fine-grained forest monitoring requires both horizontal and vertical canopy structure, including individual tree crowns and canopy height~\cite{zhao2023systematic,bergen2009remote}. Yet available supervision remains fragmented across regions, forest types, sensors, resolutions, and annotation formats~\cite{weinstein2021neon,veitch2024oamtcd,baudchon2026selvabox,troles2024bamforests}, and aligned crown and canopy-height labels are rarely available at scale. Models trained on individual real datasets therefore have limited access to complementary structural supervision and often degrade under geographic and ecological domain shift~\cite{weinstein2020cross}.

Synthetic data offer an alternative source of supervision because multiple annotation modalities can be generated jointly from known 3D geometry. This provides dense, spatially aligned labels without manual annotation while allowing systematic variation in forest composition and structure. Although synthetic data have shown promise in remote sensing and forest analysis~\cite{song2024synrs3d,van2021sidroforest,she2026scaling}, the transferability of jointly generated forest-structure supervision across heterogeneous real domains remains underexplored.

We introduce \textbf{SynthForest}, a procedurally generated overhead forest dataset with aligned RGB, metric canopy height, tree-instance masks, bounding boxes, and species metadata. SynthForest spans 11 forest configurations and diverse structural conditions, enabling supervision of both canopy-height estimation and individual tree-crown delineation. We evaluate its utility across 12 geographically and ecologically heterogeneous real-world benchmarks, including direct synthetic supervision, cross-task transfer between aligned annotation modalities, unlabeled-real adaptation, and label-efficient real-data fine-tuning.

Our main contributions are:
\begin{itemize}
    \item We introduce \textbf{SynthForest}, a procedurally generated overhead forest dataset with spatially aligned supervision for canopy-height estimation, object detection, and instance segmentation; the dataset, generation code, and trained models are publicly available.

    \item We demonstrate broad synthetic-to-real transfer across 12 heterogeneous real-world benchmarks, with models supervised using synthetic annotations outperforming geographically mismatched real supervision on multiple target domains.

    \item We demonstrate benefits beyond direct transfer: canopy-height predictions learned from synthetic supervision improve crown delineation, while synthetic pretraining substantially reduces real-label requirements for downstream adaptation.
\end{itemize}

%% file: sec/2_related-work.tex
\section{Related Work}
\label{sec:related-work}




\noindent\textbf{Individual tree-crown delineation.}
Deep learning has substantially advanced crown delineation from high-resolution aerial imagery. DeepForest~\cite{Weinstein2019Individual} established a transferable detection framework, while cross-site evaluations showed substantial performance degradation under geographic and ecological domain shift~\cite{weinstein2020cross}. Subsequent methods and datasets have expanded crown mapping to dense tropical forests and increasingly diverse domains, including Detectree2~\cite{ball2023detectree}, BAMForests~\cite{troles2024bamforests}, OAM-TCD~\cite{veitch2024oamtcd}, SelvaBox~\cite{baudchon2026selvabox}, and SelvaMask~\cite{duguay2026selvamask}. Recent work further explores foundation models and multi-dataset training for improved generalization~\cite{teng2025assessing,duguay2026selvamask}. Nevertheless, real crown annotations remain heterogeneous in geographic coverage, resolution, and annotation protocol, making broad supervised training costly.

\noindent\textbf{Canopy-height estimation.}
Canopy height is conventionally derived from active sensing, particularly airborne LiDAR, but recent work has demonstrated dense height prediction directly from optical imagery. Tolan et al.~\cite{tolan2024very} combine self-supervised visual features with dense regression against airborne-LiDAR reference maps, while CHMv2~\cite{brandt2026chmv2} substantially scales both the visual backbone and geographically diverse height supervision. These methods achieve high-resolution canopy mapping but depend on large collections of spatially aligned real imagery and LiDAR-derived targets. We investigate whether metric height supervision obtained instead from explicit synthetic forest geometry can transfer to real imagery.

\noindent\textbf{Synthetic remote sensing and forests.}
Large synthetic Earth-observation datasets such as SyntheWorld~\cite{song2024syntheworld} and SynRS3D~\cite{song2024synrs3d} demonstrate the value of simulation for land-cover and geometric scene understanding, including synthetic-to-real height transfer. Forest-specific efforts have explored synthetic crown delineation~\cite{van2021sidroforest}, multi-view forest perception~\cite{feng2025spread}, and synthetic-to-real tree segmentation from LiDAR~\cite{she2026scaling}. Together, these works establish the potential of synthetic supervision for forest vision, but existing resources generally emphasize either individual-tree annotations or dense scene geometry. To our knowledge, none jointly provide forest-scale overhead RGB imagery with aligned metric canopy height, bounding boxes, and instance masks. SynthForest is designed to fill this gap.

%% file: sec/3_dataset.tex
\begin{table}[t]
\centering
\caption{
Comparison with synthetic datasets for forest and overhead remote-sensing
vision.
\emph{Dense H.} denotes spatially dense metric height supervision
(e.g., DSM or CHM), rather than depth or per-tree height attributes.
\emph{Box} and \emph{Inst.} denote individual-tree bounding boxes and
instance masks, respectively.
$^\dagger$SPREAD provides depth and per-tree height attributes, but not
dense canopy-height maps.
}
\label{tab:synthetic_dataset_comparison}

\setlength{\tabcolsep}{1.6pt}
\scriptsize
\resizebox{\columnwidth}{!}{
\begin{tabular}{l l l c c c l}
\toprule
Dataset & View & Scene diversity & Dense H. & Box & Inst. & Scale \\
\midrule

SynthTree43k~\cite{grondin2022training}
& Ground
& Mixed forest; 2 spp.
& -- & \checkmark & \checkmark
& 43k images \\

SiDroForest~\cite{van2021sidroforest}
& Overhead
& Coniferous; 2 spp.
& -- & \checkmark & \checkmark
& 10k images \\

SyntheWorld~\cite{song2024syntheworld}
& Overhead
& General RS; multiple styles
& -- & -- & --
& 40k images \\

SynRS3D~\cite{song2024synrs3d}
& Overhead
& General RS; 6 city styles
& \checkmark & -- & --
& 69.7k images \\

SPREAD~\cite{feng2025spread}
& Ground + Overhead
& 6 forest types; 30 spp.
& --$^\dagger$ & \checkmark & \checkmark
& 19k aerial images \\

Forest Inspection~\cite{blaga2026forest}
& Overhead
& Deciduous + coniferous
& -- & -- & --
& 26.3k images \\

TreeON~\cite{grammatikaki2026treeon}
& Overhead
& Isolated trees; 17 spp.
& \checkmark & -- & --
& 3k trees \\

\midrule

\textbf{SynthForest}
& \textbf{Overhead}
& \textbf{11 forest types; 62 spp.}
& \checkmark
& \checkmark
& \checkmark
& \textbf{235 / 700 scenes} \\
& & & & & & \textbf{154k / 996k trees} \\
\bottomrule
\end{tabular}
}
\end{table}

\begin{figure*}[t]
    \centering

    \begin{minipage}[t]{0.49\textwidth}
        \vspace{0pt}
        \centering
        \includegraphics[
            width=\linewidth,
            trim=5 5 5 5,
            clip
        ]{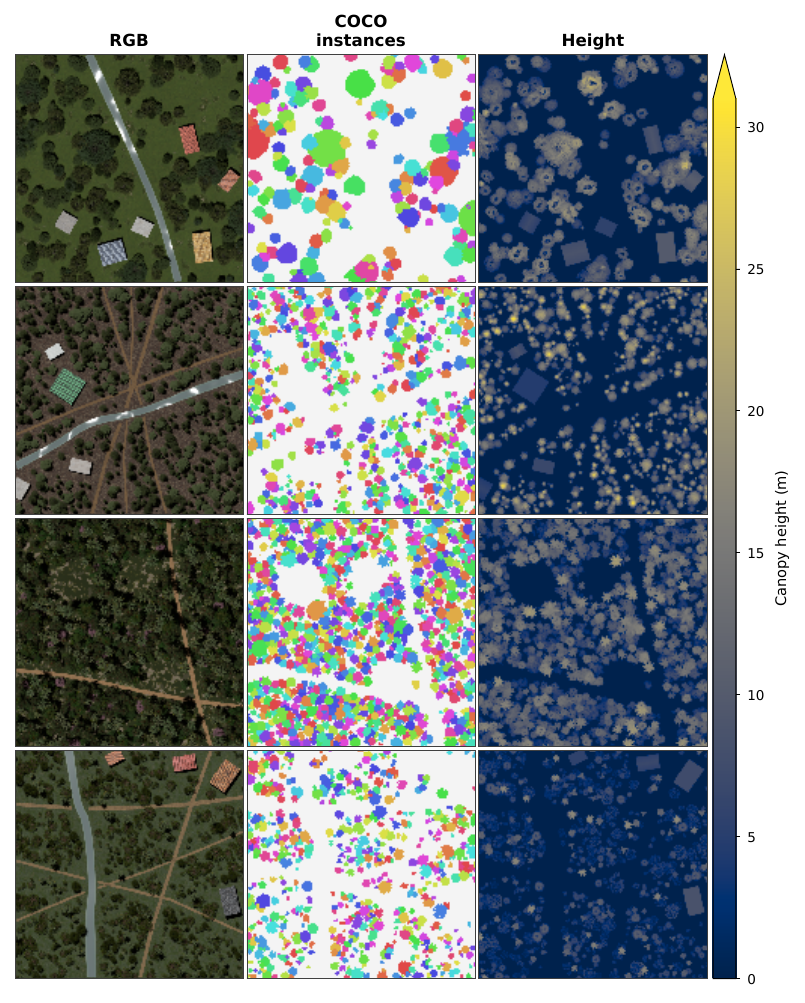}

        \vspace{-0.5mm}
        \small (a) Example SynthForest scenes and aligned annotations.
    \end{minipage}%
    \hspace{0.01\textwidth}%
    \begin{minipage}[t]{0.49\textwidth}
        \vspace{0pt}
        \centering

        \includegraphics[
            width=\linewidth,
            clip
        ]{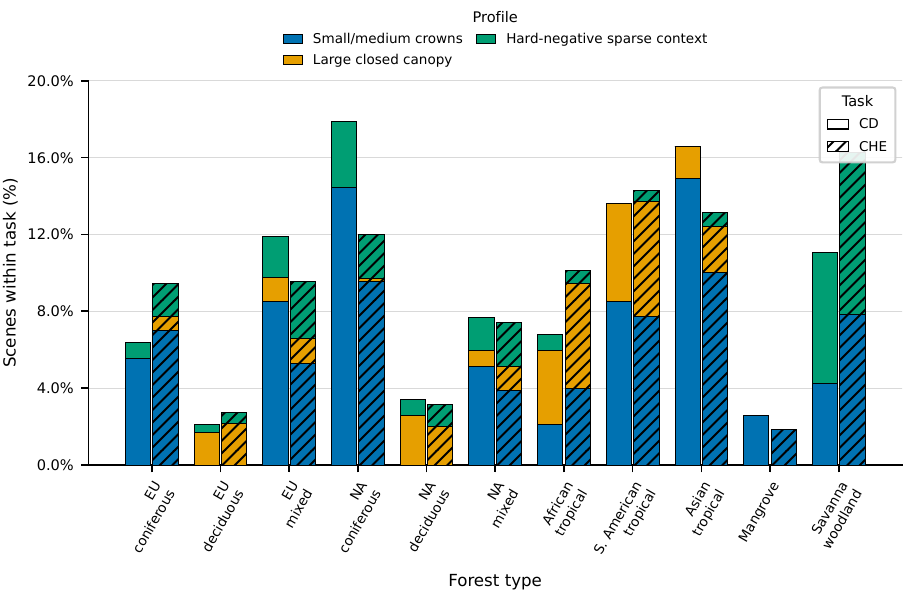}

        \vspace{-0.5mm}
        \small (b) Forest-type distribution by task dataset.

        \vspace{0.5mm}

        \includegraphics[
            width=\linewidth,
            trim=8 5 5 5,
            clip
        ]{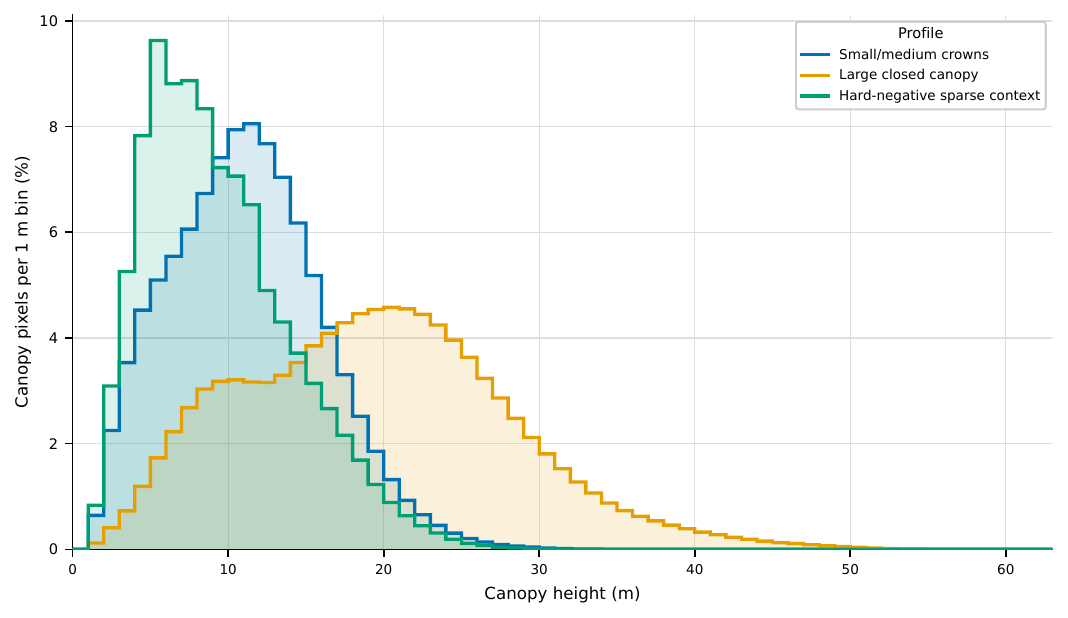}

        \vspace{-0.5mm}
        \small (c) Canopy-height distribution by structural profile.
    \end{minipage}

    \caption{
        \textbf{SynthForest examples and dataset statistics.}
        \textbf{(a)} Representative RGB, crown-instance, and canopy-height
        annotations across selected forest configurations.
        \textbf{(b)} Forest-configuration distribution in the crown-delineation
        (CD) and canopy-height estimation (CHE) collections.
        \textbf{(c)} Canopy-height distributions across the three structural
        profiles.
    }
    \label{fig:synthforest_examples_statistics}
\end{figure*}

\section{SynthForest Dataset}
\label{sec:synthforest}

SynthForest is a procedurally generated collection of overhead forest scenes with aligned RGB and geometry-derived annotations. The generator varies forest composition, stand structure, terrain, and scene context through configurable ecological and morphological priors.

Table~\ref{tab:synthetic_dataset_comparison} compares SynthForest with related synthetic datasets. While prior resources typically provide either individual-tree annotations or dense geometric supervision, SynthForest provides both at the forest-scene level.

\subsection{Procedural Scene Generation}
\label{sec:scene_generation}
Scenes are generated in Blender~\cite{blender2018} using Cycles following the pipeline in Fig.~\ref{fig:generation_workflow}: a forest configuration and structural profile determine terrain, context, species composition, and tree placement before overhead rendering.

\noindent\textbf{Tree assets and ecological composition.}
Vegetation assets are drawn from the Botaniq Tree and Grass Library\footnote{\url{https://polygoniq.com/3d/botaniq/}}. For each available species and season, we pre-generate multiple geometric variants and further randomize scale, orientation, lean, crown asymmetry, leaf density, and appearance. Tree height and crown dimensions are varied jointly following their established allometric relationship~\cite{jucker2022tallo}, while additional crown variation captures morphological plasticity observed across growing conditions~\cite{jucker2015crown}.

Species are organized into 11 regional forest configurations using the geographic occurrence information supplied with the Botaniq assets, followed by manual review. Within each configuration, species are sampled from dominant, companion, and less-frequent pools with non-uniform abundances to approximate the uneven abundance structure characteristic of forest communities~\cite{hordijk2024dominance}.

\noindent\textbf{Forest structure and placement.}
Species composition and stand structure are varied independently through three structural profiles: \emph{small/medium crowns}, \emph{large closed canopy}, and \emph{hard-negative sparse context}. These profiles control tree size, projected canopy cover, and density, with the latter additionally increasing sparse vegetation and non-forest background.

Tree locations are sampled from a spatially varying density field with crown-dependent spacing. This produces clusters and canopy gaps while constraining implausible local packing, motivated by observed spatial aggregation~\cite{condit2000spatial} and size-dependent competition for canopy space~\cite{taubert2015structure}. Terrain, ground appearance, season, and contextual elements such as trails, water, clearings, and buildings are additionally randomized; context objects act as exclusion regions during placement.

\noindent\textbf{Rendering.}
Scenes are rendered using a nadir orthographic camera at fixed GSD. Illumination is randomized by sampling sun elevation from $55^\circ$--$80^\circ$ and azimuth over $[0^\circ,360^\circ)$.

These ecological relationships motivate the structure of the generator; unless stated otherwise, numerical sampling ranges are domain-randomization priors rather than parameters fitted directly from forest inventories.

\begin{figure*}[th]
    \centering
    \includegraphics[width=\textwidth]{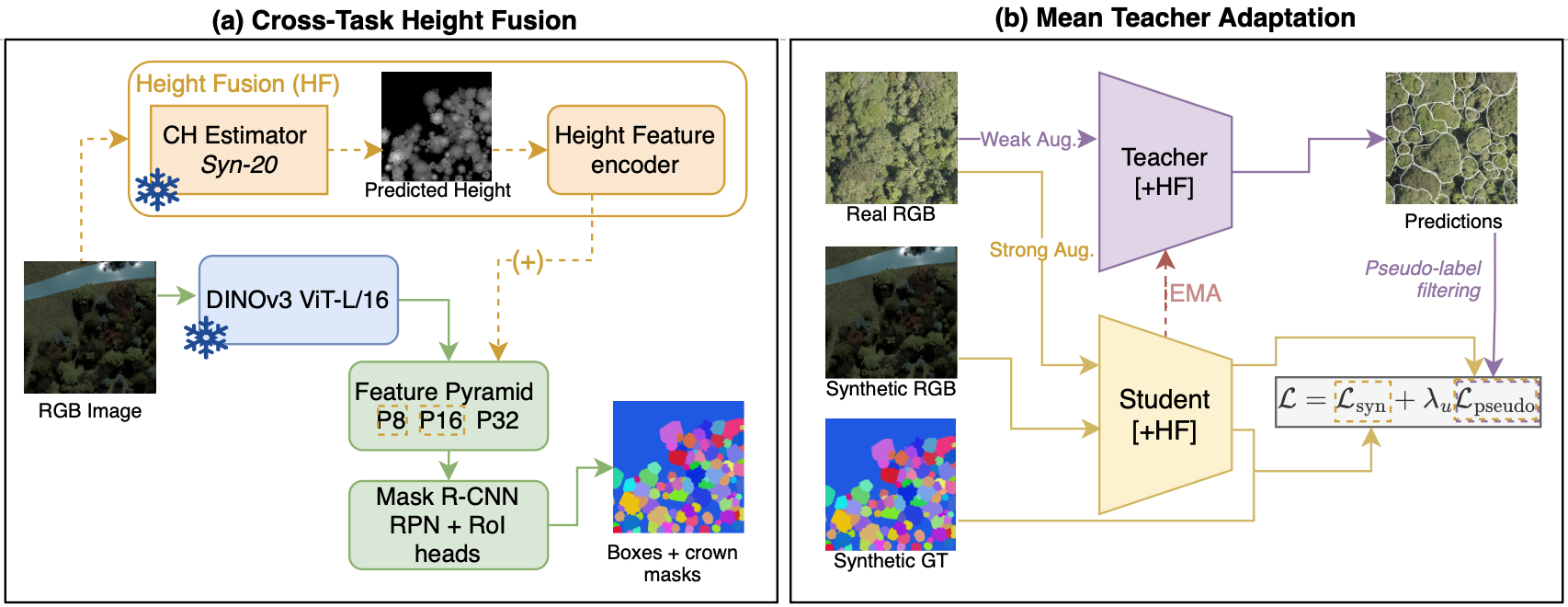}
    \caption{
    \textbf{Cross-task and synthetic-to-real transfer for crown delineation.}
    \textbf{(a)} A frozen Syn-20 height estimator predicts canopy height, which is encoded and residually fused with the detector feature pyramid.
    \textbf{(b)} Mean Teacher adapts the detector using unlabeled real RGB: an EMA teacher provides filtered pseudo-labels for the student, which is simultaneously supervised on labeled synthetic imagery.
    \emph{+HF} denotes optional height fusion; snowflakes indicate frozen components.
    }
    \label{fig:crown_transfer_methods}
\end{figure*}

\subsection{Geometry-Derived Annotations}
\label{sec:synthetic_annotations}
Known 3D scene geometry enables RGB imagery to be rendered with spatially aligned canopy height, semantic labels, and tree-instance IDs. Instance maps are converted into crown masks and bounding boxes in COCO format, while species identity is retained as metadata; experiments in this work use a single \emph{tree} category.

Before export, visibility-aware post-processing removes weak crown fragments, consolidates disconnected components, and resolves overlaps using relative canopy height. Final bounding boxes are derived from the processed instance masks.

\subsection{Dataset Composition and Statistics}
\label{sec:synthforest_statistics}

SynthForest contains 235 crown-delineation scenes with 109k visible crown instances and 700 canopy-height scenes containing nearly one million placed trees (Table~\ref{tab:synthforest_overview}). Crown scenes use finer GSD to preserve individual crown boundaries, whereas CHE scenes cover larger footprints to increase structural and spatial diversity. Both collections span the same forest configurations and structural profiles.

\begin{table}[ht]
\centering
\caption{
    Composition of the SynthForest scene collections.
    \emph{Extent} denotes the footprint of one scene; \emph{placed} counts all
    generated trees and \emph{visible} those retained as crown annotations.
}
\label{tab:synthforest_overview}

\setlength{\tabcolsep}{1.3pt}
\scriptsize
\resizebox{\columnwidth}{!}{
\begin{tabular}{l r c c c c c r r}
\toprule
Collection
& Scenes
& GSD
& Extent
& Types
& Profiles
& Spp.
& Placed
& Visible \\
&
&
(cm)
& (m)
&
&
&
& trees
& crowns
\\
\midrule

Crown
& 235
& 5
& $124\times124$
& 11
& 3
& 62
& 154,188
& 109,244 \\

CHE
& 700
& 10
& $256\times256$
& 11
& 3
& 62
& 996,157
& -- \\

\bottomrule
\end{tabular}
}
\end{table}

Figure~\ref{fig:synthforest_examples_statistics} shows representative aligned annotations and the resulting forest-type and canopy-height distributions. Rendered scenes are converted into task-specific training samples as described in Sec.~\ref{sec:experimental_setup}.

%% file: sec/4_methods.tex
\section{Methods}
\label{sec:methods}

We use established architectures to evaluate three uses of SynthForest: direct transfer to real imagery, transfer between aligned annotation modalities, and adaptation with unlabeled real imagery. All main models share a frozen visual backbone, focusing the evaluation on differences in supervision rather than backbone optimization.


\subsection{Benchmark Models}
\label{sec:benchmark_models}

All main models use a frozen DINOv3 ViT-L/16 encoder~\cite{simeoni2025dinov3}; only task-specific prediction modules are optimized. For canopy-height estimation (CHE), intermediate DINOv3 features are decoded with a DPT-style head~\cite{ranftl2021vision} to predict metric canopy height using a valid-pixel masked Smooth L1 loss.

For crown delineation, DINOv3 features are converted into a lightweight multiscale feature pyramid and passed to Mask R-CNN~\cite{he2017mask}, which is trained jointly with synthetic bounding boxes and instance masks. 

\subsection{Cross-Task Height Fusion}
\label{sec:height_fusion}

The aligned height and crown annotations in SynthForest allow us to test whether vertical canopy structure provides complementary information for crown delineation. Prior work has shown benefits from combining measured canopy-height or elevation products with spectral imagery~\cite{hao2021automated,fu2024automatic,sun2026adaptive}; here, no measured CHM or LiDAR is required.

Given RGB image $I$, the synthetic-trained height model predicts $\hat{H}=f_H(I)$. A lightweight encoder maps the prediction to the detector feature space and residually fuses it with selected pyramid levels,
\begin{equation}
    P_l' = P_l + \alpha_l E_H(\hat{H}_l),
\end{equation}
where $\alpha_l$ is learned. Thus, the detector requires only RGB at inference time, while the auxiliary structural representation is learned entirely from synthetic height supervision. Figure~\ref{fig:crown_transfer_methods}(a) illustrates the architecture.

\subsection{Synthetic-to-Real Adaptation}
\label{sec:synthetic_real_adaptation}

We additionally study transfer when unlabeled imagery from the real domains is available. During synthetic training, reference-based appearance adaptation modifies synthetic RGB while preserving its geometry-derived labels. We use histogram matching, pixel-distribution adaptation, and Fourier-domain adaptation (FDA)~\cite{Yang_2020_CVPR}.

For crown delineation, we further apply Mean Teacher adaptation~\cite{tarvainen2017mean}, following its use in cross-domain object detection~\cite{Cai_2019_CVPR,Deng_2021_CVPR}. As shown in Fig.~\ref{fig:crown_transfer_methods}(b), an EMA teacher produces filtered pseudo-labels from weakly augmented real images, while the student learns from strongly augmented counterparts together with labeled synthetic samples. Real crown annotations are not used by this objective.

%% file: sec/5_experiments.tex
\section{Experimental Setup}
\label{sec:experimental_setup}

We evaluate SynthForest on canopy-height estimation (CHE) and individual tree-crown delineation. For all synthetic-supervised models, synthetic annotations provide the only supervised signal. In all settings, these models
additionally use unlabeled RGB from the real benchmark domains for reference-based appearance adaptation of the synthetic imagery; for crown delineation, unlabeled BAMForests and SelvaMask imagery is further used for Mean Teacher training. Real annotations are used only in the explicit fine-tuning experiments and for final evaluation.

\subsection{Canopy-Height Estimation}
\label{sec:experiments_height}

\noindent\textbf{Synthetic data and resolution.}
CHE scenes are rendered at $10$\,cm GSD and split $80/20$ by scene before tiling into non-overlapping $256\times256$ samples. From the resulting synthetic data, we select a subset of approximately $7.5$k tiles for training and validation. Our main model, \emph{Syn-20}, uses imagery and targets downsampled to $20$\,cm. Rendering first at finer resolution preserves sub-pixel crown structure before aggregation and reduces overly sharp renderer-specific detail. RGB and height are downsampled separately; canopy-top-preserving aggregation is used for height to avoid suppressing local crown maxima. 

We compare Syn-20 against a real-supervised baseline trained on NEON (Real-NEON) and the synthetic SynRS3D-based RS3DAda model~\cite{song2024synrs3d}.

\noindent\textbf{Real benchmarks.}
Synthetic-to-real transfer is evaluated on \textit{France}, \textit{Virtual Shizuoka}, \textit{NEON}, and \textit{S\~ao Paulo Forest}, summarized in Table~\ref{tab:real_benchmarks}(a). Real height labels are not used to optimize or select the synthetic-supervised models; unlabeled benchmark RGB is used only for the appearance-adaptation transformations described below.

\begin{table}[t]
\centering
\caption{
Real-world benchmarks used for evaluation.
\textbf{(a)} Canopy-height estimation (CHE): \emph{RGB GSD} denotes the
model-input resolution and \emph{Height ref.} the source and effective
resolution of the reference height product.
\textbf{(b)} Crown delineation: \emph{Scope} indicates whether annotations
cover all visible crowns or a subset, and \emph{Poly.} denotes polygon
availability.
$^\ast$BCI50ha includes repeated observations of some trees across acquisition dates.
}
\label{tab:real_benchmarks}

\scriptsize
\setlength{\tabcolsep}{1.8pt}

\textbf{(a) Canopy-height estimation}\\[1mm]
\begin{tabular*}{\columnwidth}{@{\extracolsep{\fill}}l l c l c@{}}
\toprule
Dataset & Region & RGB GSD & Height ref. & Test scenes \\
\midrule
France           & France         & 20\,cm & IGN LiDAR HD, 50\,cm    & 30  \\
NEON             & USA, P.\ Rico  & 50\,cm & NEON CHM, 1\,m           & 142 \\
S\~ao Paulo      & Brazil         & 50\,cm & GeoSampa nDSM, 50\,cm    & 1   \\
V.\ Shizuoka     & Japan          & 20\,cm & DSM--DTM, 50\,cm         & 85  \\
\bottomrule
\end{tabular*}

\vspace{2mm}

\textbf{(b) Tree-crown delineation}\\[1mm]
\begin{tabular*}{\columnwidth}{@{\extracolsep{\fill}}l l r c c c@{}}
\toprule
Dataset & Biome & \# Crowns & GSD (cm) & Scope & Poly. \\
\midrule
BAMForests~\cite{troles2024bamforests}         & temperate & 27k  & 1.6--1.8 & All    & \checkmark \\
NeonTreeEvaluation~\cite{weinstein2021neon}    & temperate & 16k  & 10       & All    & --         \\
QuebecTrees~\cite{cloutier2024quebectrees}     & temperate & 23k  & 1.9      & Subset & \checkmark \\
\midrule
BCI50ha~\cite{vasquez2023bci50}                & tropical  & 4.7k$^\ast$ & 4.5 & Subset & \checkmark \\
Detectree2~\cite{ball2023detectree}            & tropical  & 3.8k & 10       & Subset & \checkmark \\
SelvaBox~\cite{baudchon2026selvabox}           & tropical  & 83k  & 1.2--5.1 & All    & --         \\
SelvaMask~\cite{duguay2026selvamask}           & tropical  & 8.9k & 1.3--3.5 & All    & \checkmark \\
\midrule
OAM-TCD~\cite{veitch2024oamtcd}                & mostly urban & 280k & 10 & All & \checkmark \\
\bottomrule
\end{tabular*}
\end{table}

France is constructed from spatially sampled $1\,\mathrm{km}^2$ scenes around the For\^et d'Orient--Troyes region using IGN Ortho Express imagery\footnote{\scriptsize\url{https://www.data.gouv.fr/datasets/ortho-express}} and the IGN LiDAR HD normalized height model\footnote{\scriptsize\url{https://www.data.gouv.fr/datasets/mnh-lidar-hd}}.
For Virtual Shizuoka, reference heights are derived from the 2025 airborne LiDAR collection,\footnote{\scriptsize\url{https://registry.opendata.aws/virtual_shizuoka/}} by subtracting the supplied terrain model from a maximum-elevation rasterization of the point cloud.
NEON pairs AOP RGB imagery~\cite{neon_rgb} with its $1$\,m Ecosystem Structure canopy-height product~\cite{neon_chm}, using forest sites drawn from the CHMv1/CHMv2 data pipeline~\cite{tolan2024very,brandt2026chmv2}. 
S\~ao Paulo Forest follows the GeoSampa\footnote{\scriptsize\url{https://geosampa.prefeitura.sp.gov.br/PaginasPublicas/_SBC.aspx}} LiDAR-derived benchmark of Song et al.~\cite{song2026enhancing}. Predictions are evaluated on the native effective grid of each reference height product.

\noindent\textbf{Training.}
Syn-20 is trained for $15{,}000$ iterations with AdamW, automatic mixed precision, and an effective batch size of $4$. Training uses standard geometric and photometric augmentation together with FDA, histogram matching, and pixel-distribution adaptation using unlabeled RGB from the four benchmark domains. The checkpoint from the final training iteration is used for all real-world evaluations.

\subsection{Tree-Crown Delineation}
\label{sec:experiments_crown}

\noindent\textbf{Synthetic training data.}
We use the crown collection described in Table~\ref{tab:synthforest_overview}. Scenes are split $80/20$ into training and validation sets before tiling. Each scene is divided into $992\times992$ pixel tiles with $30\%$ overlap, reducing crown truncation at tile boundaries while retaining surrounding context. Empty and background-only tiles are retained. The resulting dataset contains approximately $3.5$k tiles.

\noindent\textbf{Real benchmarks.}
We evaluate crown delineation across eight heterogeneous real-world datasets spanning tropical, temperate, and predominantly urban environments (Table~\ref{tab:real_benchmarks}(b)). Where available, we use the standardized CanopyRS preprocessing~\cite{baudchon2026selvabox}, including tiled imagery, COCO annotations, and predefined folds.

Bounding-box evaluation is performed on all datasets. Polygon-based evaluation is additionally performed where compatible crown polygons are available; annotation scope varies between exhaustive crown mapping and labeled subsets as indicated in Table~\ref{tab:real_benchmarks}(b).

\noindent\textbf{Training and augmentation.}
Training uses multiresolution resizing to
\(\{512,608,704,800,896,992\}\) pixels and random crops of $384$--$992$ pixels with probability $0.5$; evaluation uses $992$ pixels. Additional augmentation includes flips, rotations, photometric perturbations, blur, noise, compression, and resolution degradation. Histogram matching and pixel-distribution adaptation are additionally applied using unlabeled RGB from the real benchmark training sets.

Mask R-CNN is trained for $8{,}000$ iterations using AdamW and automatic mixed precision; Mask R-CNN uses an effective batch size of $4$. No real crown annotations are used to optimize these synthetic-supervised models.

\noindent\textbf{Labeled real-data fine-tuning.}
To measure annotation efficiency, we fine-tune the best synthetic-pretrained model, Mask R-CNN with height fusion and Mean Teacher adaptation, using $1\%$, $5\%$, $10\%$, $15\%$, $20\%$, $25\%$, $50\%$, $75\%$, and $100\%$ of the BAMForests and SelvaMask training sets, both individually and combined. For the combined setting, each fraction is sampled independently within each dataset before merging.

We report performance both on the fine-tuning domains and on the remaining benchmarks. As a matched baseline, models are also trained without synthetic pretraining using identical real-data subsets. The comparison therefore measures the benefit of the full SynthForest-based initialization at a fixed labeled-data budget.

\noindent\textbf{Height-fusion configuration.}
Height maps are precomputed with Syn-20 after resampling detector RGB to $20$\,cm GSD and are then resampled back to the detector grid. The main Mask R-CNN configuration fuses height at $P_8$ and $P_{16}$; predictions are clipped to $[0,60]$\,m before normalization and feature encoding.

\noindent\textbf{Mean Teacher configuration.}
Mean Teacher uses unlabeled BAMForests and SelvaMask training imagery and runs for $8{,}000$ iterations. We set the EMA decay to $\alpha=0.999$ and linearly increase the unsupervised loss weight from $0.1$ to $0.8$ over the first $10\%$ of adaptation. Pseudo-labels require confidence $\geq0.55$; additional size, validity, NMS, and instance-count filters are reported in the supplementary material.

\subsection{Evaluation Protocol}
\label{sec:evaluation_protocol}

\noindent\textbf{Canopy-height metrics.}
For CHE, we report mean absolute error (MAE), MAE restricted to reference heights above $10$\,m ($\mathrm{MAE}_{>10}$), and root mean squared error (RMSE), all in metres. The restricted metric emphasizes errors over established canopy while reducing the influence of background and low vegetation. Predictions are aligned to the effective spatial resolution of each reference height product before evaluation.

\noindent\textbf{Crown metrics.}
For crown delineation, we report COCO-style bounding-box $\mathrm{mAP}_{50:95}$ and $\mathrm{mAR}_{50:95}$ with up to $500$ detections per image. For datasets with compatible crown annotations, we additionally report raster-level $\mathrm{RF1}_{75}$ following SelvaBox~\cite{baudchon2026selvabox}. Predictions from overlapping tiles are first merged and filtered by NMS, then greedily matched to reference crowns at IoU $\geq0.75$ before computing F1.

Macro mAP is the unweighted mean across all eight benchmarks. For Mean Teacher experiments, we additionally report \emph{MT-held-out (MT-HO) mAP} over QuebecTrees, NeonTreeEvaluation, OAM-TCD, SelvaBox, BCI50ha, and Detectree2, excluding BAMForests and SelvaMask because their unlabeled imagery is used for Mean Teacher adaptation. Macro $\mathrm{RF1}_{75}$ is averaged over the five datasets supporting raster-level evaluation.



%% file: sec/6_results.tex
\section{Results}
\label{sec:results}

\begin{table}[t]
\centering
\caption{
Canopy-height estimation on real benchmarks (m; $\downarrow$ better).
Real = NEON-supervised; RS3D = RS3DAda~\cite{song2024synrs3d};
Syn = SynthForest Syn-20. \textbf{Bold} denotes the best result per dataset.
}
\label{tab:height_results}

\footnotesize
\setlength{\tabcolsep}{2.4pt}
\renewcommand{\arraystretch}{0.92}
\begin{tabular*}{\columnwidth}{@{\extracolsep{\fill}}llccc@{}}
\toprule
Dataset & Train
& MAE$\downarrow$
& MAE$_{>10}\downarrow$
& RMSE$\downarrow$ \\
\midrule

\multirow{3}{*}{France}
& Real & 3.59 & 7.65 & 5.33 \\
& RS3D & 5.29 & 11.51 & 7.02 \\
& Syn  & \textbf{2.58} & \textbf{4.76} & \textbf{4.08} \\
\midrule

\multirow{3}{*}{NEON}
& Real & \textbf{2.69} & \textbf{5.98} & \textbf{3.77} \\
& RS3D & 4.14 & 9.19 & 5.27 \\
& Syn  & 4.33 & 7.80 & 5.65 \\
\midrule

\multirow{3}{*}{S\~ao Paulo}
& Real & \textbf{3.33} & \textbf{3.82} & \textbf{4.97} \\
& RS3D & 6.47 & 10.42 & 8.98 \\
& Syn  & 4.79 & 6.30 & 6.90 \\
\midrule

\multirow{3}{*}{V. Shizuoka}
& Real & 9.11 & 9.46 & 11.33 \\
& RS3D & 14.90 & 15.64 & 15.90 \\
& Syn  & \textbf{8.26} & \textbf{8.43} & \textbf{9.90} \\
\bottomrule
\end{tabular*}
\end{table}

\begin{figure}[t]
    \centering
    \includegraphics[
        width=\columnwidth
    ]{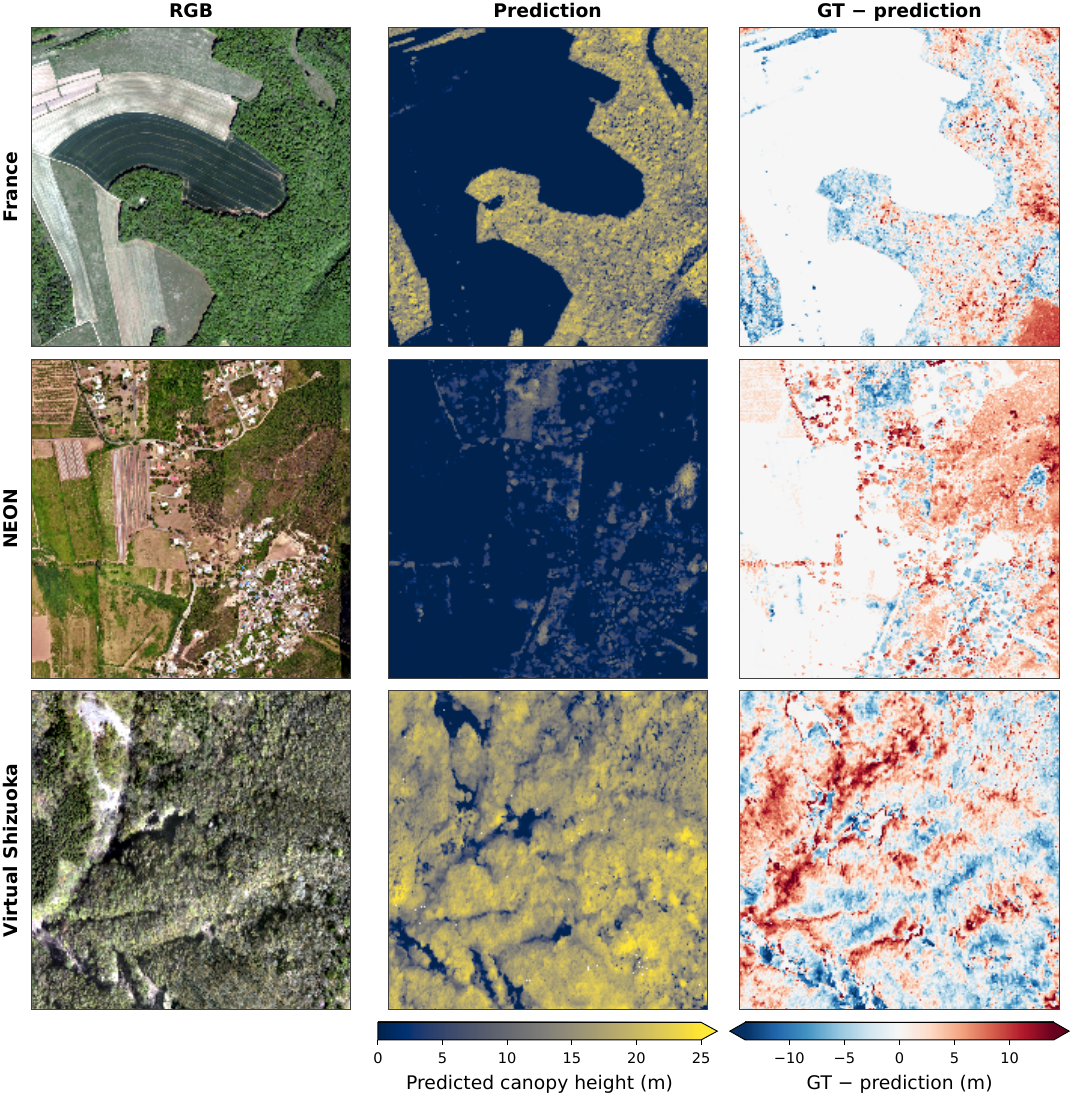}
    \caption{
        \textbf{Qualitative canopy-height predictions on real-world benchmarks.} 
        Columns show the input RGB, the Syn-20 prediction (m), and the error GT~$-$~prediction against the reference height product; red indicates underestimation and blue overestimation.
    }
    \label{fig:height_qualitative_results}
\end{figure}

\begin{figure}[t]
    \centering
    \includegraphics[
        width=\columnwidth
    ]{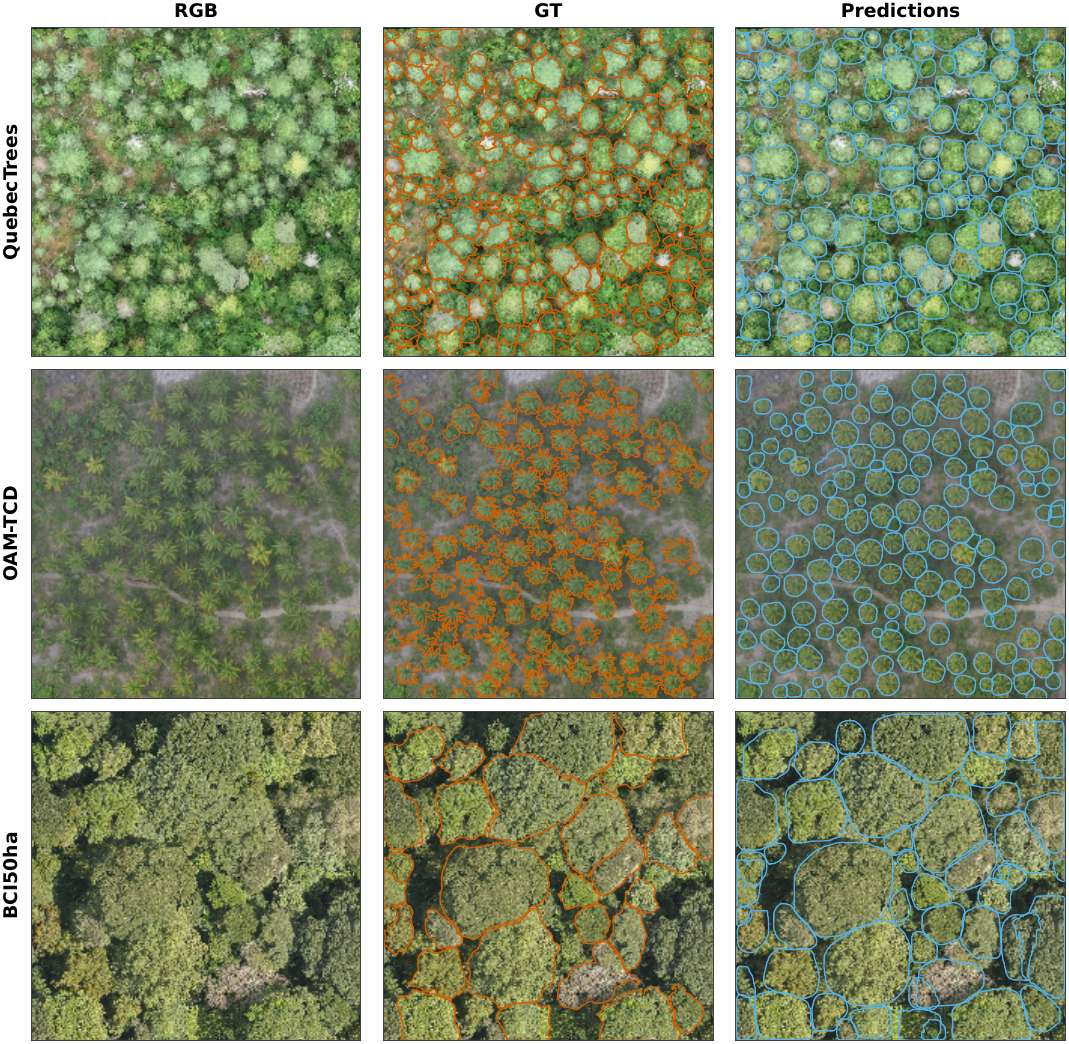}
    \caption{
        \textbf{Qualitative crown-delineation results on real-world benchmarks.}
        Columns show the input RGB, reference crowns (orange), and predictions of the synthetic-supervised Mask R-CNN + HF + MT model (blue). 
    }
    \label{fig:crown_qualitative_results}
\end{figure}

\begin{figure}[ht]
    \centering
    \includegraphics[
        width=\columnwidth
    ]{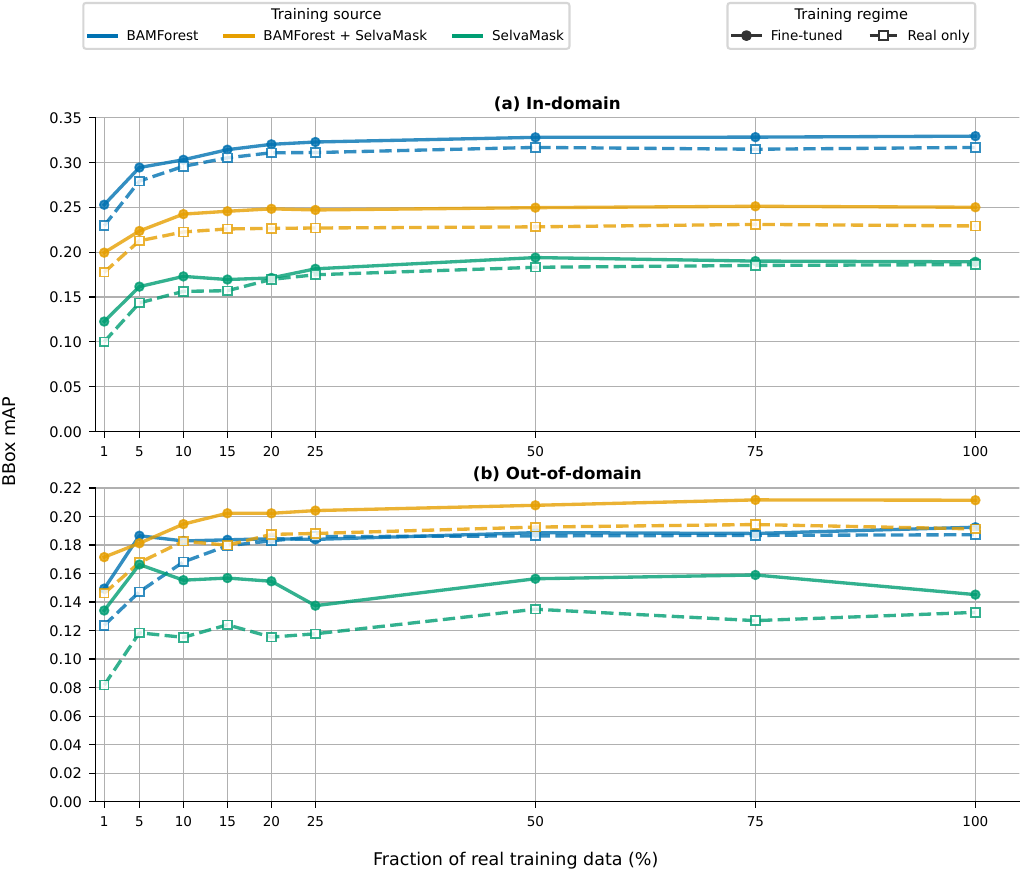}

    \caption{
    \textbf{Effect of labeled real-data availability on detection performance.}
    \textbf{(a)} In-domain mAP on the fine-tuning source(s);
    \textbf{(b)} cross-domain mAP averaged over the remaining benchmarks.
    Solid lines denote SynthForest pretraining followed by fine-tuning and dashed
    lines matched real-only training; colors indicate the real-data source.
    }
    \label{fig:finetuning_data_efficiency}
\end{figure}











\noindent\textbf{Synthetic supervision transfers across real forest domains.}
For canopy-height estimation, Syn-20 is the stronger synthetic model on $10/12$ dataset--metric combinations (Table~\ref{tab:height_results}), outperforming RS3DAda on all metrics in France, S\~ao Paulo, and Virtual Shizuoka. It also surpasses the real NEON-trained baseline on all metrics in France and Virtual Shizuoka, including MAE reductions from $3.59$ to $2.58$\,m and from $9.11$ to $8.26$\,m, respectively. Real-NEON remains strongest on NEON and S\~ao Paulo, reflecting the advantage of geographically matched real supervision.

For crown delineation, the synthetic-supervised Mask R-CNN reaches $15.12$ macro mAP across eight benchmarks (Table~\ref{tab:crown_all_results}), exceeding the SelvaMask-trained baseline ($13.89$). On OAM-TCD it reaches $19.28$ mAP, compared with $16.54$ for the strongest real-supervised baseline on that dataset, although the combined BAMForests+SelvaMask model remains stronger overall ($20.35$ macro mAP). Thus, broad transfer is obtained without real crown labels for optimization. Qualitative examples across both tasks are shown in Figs.~\ref{fig:height_qualitative_results} and~\ref{fig:crown_qualitative_results}.

\begin{table*}[ht]
\centering

\caption{
Bounding-box performance across eight real crown benchmarks.
\textbf{Bold} denotes the best synthetic-based result and
\underline{underlined} the best real-supervised baseline.
BF = BAMForests, SM = SelvaMask, Syn = SynthForest, and subscript $u$ denotes
unlabeled imagery used by Mean Teacher.
Macro mAP averages all eight datasets; MT-HO mAP excludes BF and SM;
macro $\mathrm{RF1}_{75}$ averages the five datasets supporting the metric.
}
\label{tab:crown_all_results}

\setlength{\tabcolsep}{2.7pt}
\scriptsize

\begin{tabular*}{\textwidth}{@{\extracolsep{\fill}}llccc ccc ccc ccc@{}}
\toprule
& &
\multicolumn{9}{c}{\textit{Temperate}} &
\multicolumn{3}{c}{\textit{Mixed-biome urban}} \\
\cmidrule(lr){3-11}
\cmidrule(lr){12-14}

& &
\multicolumn{3}{c}{BAMForests} &
\multicolumn{3}{c}{QuebecTrees} &
\multicolumn{3}{c}{NeonTreeEvaluation} &
\multicolumn{3}{c}{OAM-TCD} \\
\cmidrule(lr){3-5}
\cmidrule(lr){6-8}
\cmidrule(lr){9-11}
\cmidrule(lr){12-14}

Model & Train
& mAP & mAR & $\mathrm{RF1}_{75}$
& mAP & mAR & $\mathrm{RF1}_{75}$
& mAP & mAR & $\mathrm{RF1}_{75}$
& mAP & mAR & $\mathrm{RF1}_{75}$ \\
\midrule

M.R-CNN & SM
& 10.48 & 25.25 & --
& 10.31 & 19.84 & 20.26
& 2.22 & 8.81 & --
& 12.01 & 24.00 & -- \\

M.R-CNN & BF
& \underline{31.83} & \underline{42.97} & --
& 17.25 & 24.13 & 22.79
& \underline{10.11} & \underline{19.72} & --
& 13.44 & 20.91 & -- \\

M.R-CNN & BF+SM
& 31.26 & 42.36 & --
& \underline{18.67} & \underline{26.22} & \underline{25.06}
& 7.34 & 15.75 & --
& \underline{16.54} & \underline{25.38} & -- \\

\midrule

M.R-CNN & Syn
& 16.91 & 28.55 & --
& 15.11 & 23.15 & 21.76
& 4.14 & 10.68 & --
& 19.28 & 26.61 & -- \\

M.R-CNN + HF & Syn
& 16.84 & 28.27 & --
& \textbf{16.06} & \textbf{23.71} & \textbf{22.10}
& 4.22 & 11.28 & --
& \textbf{20.90} & 28.41 & -- \\

M.R-CNN + MT & Syn+BF$_u$+SM$_u$
& 18.59 & \textbf{29.50} & --
& 14.79 & 22.08 & 20.73
& 3.97 & 10.27 & --
& 19.21 & 28.50 & -- \\

M.R-CNN + HF + MT & Syn+BF$_u$+SM$_u$
& \textbf{18.84} & 29.45 & --
& 13.91 & 21.26 & 20.63
& \textbf{4.68} & \textbf{11.86} & --
& 20.10 & \textbf{29.63} & -- \\

\bottomrule
\end{tabular*}

\vspace{2mm}

\begin{tabular*}{\textwidth}{@{\extracolsep{\fill}}llccc ccc ccc ccc ccc@{}}
\toprule
& &
\multicolumn{12}{c}{\textit{Tropical}} &
\multicolumn{3}{c}{\textit{Cross-dataset summary}} \\
\cmidrule(lr){3-14}
\cmidrule(lr){15-17}

& &
\multicolumn{3}{c}{SelvaMask} &
\multicolumn{3}{c}{SelvaBox} &
\multicolumn{3}{c}{BCI50ha} &
\multicolumn{3}{c}{Detectree2} &
\multicolumn{3}{c}{Macro} \\
\cmidrule(lr){3-5}
\cmidrule(lr){6-8}
\cmidrule(lr){9-11}
\cmidrule(lr){12-14}
\cmidrule(lr){15-17}

Model & Train
& mAP & mAR & $\mathrm{RF1}_{75}$
& mAP & mAR & $\mathrm{RF1}_{75}$
& mAP & mAR & $\mathrm{RF1}_{75}$
& mAP & mAR & $\mathrm{RF1}_{75}$
& mAP & MT-HO mAP & $\mathrm{RF1}_{75}$ \\
\midrule

M.R-CNN & SM
& \underline{18.60} & \underline{25.14} & \underline{24.97}
& 16.42 & \underline{25.78} & \underline{22.27}
& 26.78 & 45.58 & 23.67
& 14.26 & 32.03 & 18.25
& 13.89 & 13.67 & 21.88 \\

M.R-CNN & BF
& 11.59 & 16.67 & 15.87
& 15.14 & 22.03 & 18.62
& \underline{36.54} & \underline{52.45} & \underline{34.69}
& \underline{23.91} & \underline{39.29} & \underline{28.15}
& 19.98 & \underline{19.40} & 24.02 \\

M.R-CNN & BF+SM
& 16.08 & 22.74 & 20.30
& \underline{16.71} & 24.99 & 21.24
& 33.90 & 51.28 & 30.51
& 22.34 & 37.56 & 24.60
& \underline{20.35} & 19.25 & \underline{24.34} \\

\midrule

M.R-CNN & Syn
& 11.87 & 18.83 & 15.01
& \textbf{13.85} & \textbf{22.41} & 15.96
& 22.74 & 40.57 & 18.24
& 17.03 & 32.46 & 15.45
& 15.12 & 15.36 & 17.28 \\

M.R-CNN + HF & Syn
& \textbf{12.16} & \textbf{19.22} & 16.04
& 13.61 & 22.34 & \textbf{16.11}
& 23.01 & 40.28 & \textbf{19.07}
& 17.08 & 32.40 & \textbf{15.55}
& 15.49 & 15.81 & \textbf{17.77} \\

M.R-CNN + MT & Syn+BF$_u$+SM$_u$
& 12.03 & 18.02 & \textbf{16.49}
& 13.48 & 19.94 & 15.11
& 25.44 & 40.86 & 15.92
& 17.69 & 32.32 & 13.71
& 15.65 & 15.76 & 16.39 \\

M.R-CNN + HF + MT & Syn+BF$_u$+SM$_u$
& 11.98 & 17.79 & 16.46
& 13.24 & 19.46 & 15.25
& \textbf{25.72} & \textbf{41.20} & 16.50
& \textbf{18.81} & \textbf{33.47} & 15.03
& \textbf{15.91} & \textbf{16.08} & 16.77 \\

\bottomrule
\end{tabular*}
\end{table*}


\noindent\textbf{Synthetic height provides complementary structural supervision.}
Height fusion improves macro mAP from $15.12$ to $15.49$, MT-HO mAP from $15.36$ to $15.81$, and macro $\mathrm{RF1}_{75}$ from $17.28$ to $17.77$ (Table~\ref{tab:crown_all_results}), with mAP gains on six of eight benchmarks. Because the height signal is predicted from RGB by Syn-20 rather than obtained from real LiDAR, these gains show that SynthForest's aligned height supervision can provide transferable structural information for crown detection.

\noindent\textbf{Unlabeled real imagery further improves detection transfer.}
Mean Teacher raises macro mAP from $15.12$ to $15.65$, while combining it with height fusion gives the strongest synthetic-based detection result: $15.91$ macro mAP and $16.08$ MT-HO mAP, gains of $+0.79$ and $+0.72$ over the baseline, with improvements on four of the six held-out benchmarks. In contrast, height fusion alone achieves the highest macro $\mathrm{RF1}_{75}$ ($17.77$), suggesting that the additional Mean Teacher gains in bounding-box mAP do not translate to raster-level crown accuracy.


\noindent\textbf{SynthForest-based initialization reduces labeled-data requirements.}
Across the 27 training-source and label-fraction settings in
Fig.~\ref{fig:finetuning_data_efficiency}, fine-tuning from the full
SynthForest-based initialization outperforms the corresponding real-only model
in-domain in all cases and cross-domain in 26/27, with the largest gains at low
label budgets. Using only $15\%$ of BAMForests labels reaches $99.2\%$ of the
full-data real-only in-domain performance and $98.1\%$ of its cross-domain
performance. With combined BAMForests+SelvaMask supervision, $10\%$ of the
labels already exceeds the corresponding full-data real-only baseline in both
settings.

%% file: sec/7_discussion.tex
\section{Discussion and Conclusion}

SynthForest provides transferable supervision for complementary forest-mapping tasks across 12 real-world benchmarks spanning substantial geographic, ecological, and resolution shifts. Its forest-specific synthetic height supervision outperforms the more generic SynRS3D baseline on most comparisons, while aligned height and crown annotations enable cross-task gains in crown delineation. SynthForest-based initialization also substantially reduces the amount of labeled real data required to approach or exceed full-data real-only baselines.

Important gaps remain. Real height supervision is strongest on NEON and S\~ao Paulo, while Mean Teacher improves bounding-box detection without improving raster-level crown accuracy. SynthForest also captures only part of global ecological variability and is constrained by available 3D assets, manually specified generation priors, nadir orthographic rendering, and limited sensor and atmospheric modeling. Moreover, coarse real height references cannot validate synthetic predictions below their effective resolution. Future work should expand ecological and sensor diversity, exploit additional annotation modalities, and investigate stronger transfer strategies. Overall, SynthForest provides a controlled testbed for studying how structured synthetic supervision can complement costly and geographically limited real forest annotations.

%% file: sec/8_acknowledgments.tex
\section*{Acknowledgments}
This work was supported by JST NEXUS (Grant No. JPMJNX25CA), JST CRONOS (Grant No. JPMJCS25K5); the JSPS, KAKENHI under Grant Number 26K21262.

\noindent\textbf{Use of AI tools.} We used Claude Opus 5.5 and Codex with GPT-5.6 Sol to survey literature and public statistics underlying the generation priors, propose candidate priors, species compositions, and parameter ranges, implement the generator code, and edit the manuscript. GPT-5.6 Sol was used mainly for implementation and Claude Opus~5.5 for cross-checking priors, parameters, and code. The authors verified all suggestions against the cited sources, checked references, and take full responsibility for the paper and the released code.

%% file: sec/9_supplements.tex
\section{Additional Dataset Details}
\label{sec:supp_dataset}

This section provides additional details on the composition and preparation of SynthForest, complementing the dataset description in Sec.~3 and the task-specific preprocessing in Sec.~5 of the main paper. We first report the provenance of the generated scene collections and the controls defining their structural profiles, and then describe how rendered scenes are converted into the samples used for training.

\subsection{Generation Configuration and Provenance}
\label{sec:supp_generation_details}

SynthForest is assembled from several generation batches that differ in structural profile, scene extent, and tree-asset sampling. Table~\ref{tab:synthforest-generation-batches} reports their provenance and the resulting numbers of placed trees and visible crown annotations. The crown collection contains both a legacy small/medium-crown batch and later batches generated using the unified asset-pool pipeline; the canopy-height collection uses the latter pipeline throughout.

\begin{table}[ht]
    \centering
    \caption{
        Generation-batch provenance for the crown-delineation and canopy-height collections.
    }
    \label{tab:synthforest-generation-batches}
    \small
    \setlength{\tabcolsep}{4pt}
    \renewcommand{\arraystretch}{1.12}
        \begin{tabular*}{\textwidth}{@{\extracolsep{\fill}}llrrrlrr@{}}
            \toprule
            Task & Profile / batch & Scenes & GSD (cm) & Extent (m) & Tree source & Placed trees & Visible crowns \\
            \midrule
            Crown & S/M legacy & 75 & 5 & 160 & Direct asset pack & 98,019 & 70,400 \\
            Crown & HN & 40 & 5 & 124 & Asset pool & 1,157 & 1,132 \\
            Crown & LCC & 40 & 5 & 124 & Asset pool & 6,176 & 4,712 \\
            Crown & S/M current & 80 & 5 & 124 & Asset pool & 48,836 & 33,000 \\
            \cmidrule(lr){2-8}
            & \textbf{Crown total} & \textbf{235} & & & & \textbf{154,188} & \textbf{109,244} \\
            \midrule
            Canopy height & HN & 150 & 10 & 256 & Asset pool & 17,061 & -- \\
            Canopy height & LCC & 150 & 10 & 256 & Asset pool & 93,436 & -- \\
            Canopy height & S/M & 400 & 10 & 256 & Asset pool & 885,660 & -- \\
            \cmidrule(lr){2-8}
            & \textbf{Height total} & \textbf{700} & & & & \textbf{996,157} & -- \\
            \bottomrule
        \end{tabular*}
\end{table}

The three structural profiles vary tree size, density, and target canopy closure independently of forest configuration. S/M denotes small/medium crowns, LCC large closed canopy, and HN hard-negative sparse context. Table~\ref{tab:synthforest-generation-profiles} summarizes the principal profile-level controls. Across profiles, generation uses the same 11 forest configurations and 62 tree species, with 50 prebuilt variants per available species--season pair. Summer and autumn are sampled with probabilities 0.7 and 0.3, respectively; all scenes use nadir orthographic rendering with 64 samples and seed 42. D/M/S denote the dense, medium, and sparse sampling weights.

\begin{table}[ht]
    \centering
    \caption{
        Structural-profile composition and principal generation controls.
    }
    \label{tab:synthforest-generation-profiles}
    \small
    \setlength{\tabcolsep}{4pt}
    \renewcommand{\arraystretch}{1.12}
        \begin{tabularx}{\textwidth}{@{}lrrrrcl>{\raggedright\arraybackslash}X@{}}
            \toprule
            Profile & Crown scenes & Height scenes & Tree scale & Density range & D/M/S weights & Closure & Design intent \\
            \midrule
            S/M & 155 & 400 & 0.55--0.90 & Biome-specific & 0.35/0.40/0.25 & 0.82 & Small-to-medium crowns and mixed context \\
            LCC & 40 & 150 & 1.05--1.45 & Biome-specific & 0.60/0.30/0.10 & 0.93 & Large crowns with high canopy cover and overlap \\
            HN & 40 & 150 & 0.55--0.95 & 0.00--0.60 & 0.10/0.20/0.70 & 0.55 & Empty-to-sparse terrain and context distractors \\
            \bottomrule
        \end{tabularx}
\end{table}

\subsection{Forest Configurations and Species Pools}
\label{sec:supp_forest_configs}

Forest configuration determines the candidate species composition and configuration-level terrain and scatter priors, while the structural profiles in Table~\ref{tab:synthforest-generation-profiles} independently control broad stand structure. Table~\ref{tab:synthforest-forest-configs} summarizes the 11 forest configurations used in the generated collections. Species are assigned to dominant, companion, and rare pools, listed in Tables~\ref{tab:synthforest-species-temperate}--\ref{tab:synthforest-species-other}. The union of these pools contains 62 species. These settings are generation priors rather than distributions fitted directly to forest inventories.

\begin{table}[ht]
    \centering
    \caption{
        Forest configurations and principal configuration-level generation priors. D/C/R gives the number of species in the dominant, companion, and rare pools.
    }
    \label{tab:synthforest-forest-configs}
    \small
    \setlength{\tabcolsep}{4pt}
    \renewcommand{\arraystretch}{1.08}
        \begin{tabular*}{\textwidth}{@{\extracolsep{\fill}}lccrrrr@{}}
            \toprule
            Configuration & Species & D/C/R & Density & Tree scale & Closure & Elevation (m) \\
            \midrule
            EU coniferous        & 13 & 3/5/5 & 0.60--1.00 & 0.92--1.14 & 0.88 & $-3.5$--6.0 \\
            EU deciduous         & 17 & 3/7/7 & 0.55--0.95 & 0.88--1.16 & 0.84 & $-2.5$--4.5 \\
            EU mixed             & 17 & 3/8/6 & 0.55--1.00 & 0.90--1.15 & 0.88 & $-3.0$--5.5 \\
            NA coniferous        & 11 & 3/4/4 & 0.55--1.00 & 0.92--1.15 & 0.88 & $-4.0$--7.0 \\
            NA deciduous         & 13 & 3/5/5 & 0.50--0.95 & 0.88--1.16 & 0.84 & $-2.5$--4.5 \\
            NA mixed             & 14 & 3/5/6 & 0.55--1.00 & 0.90--1.15 & 0.88 & $-3.5$--6.0 \\
            African tropical     & 14 & 3/5/6 & 0.65--1.00 & 0.90--1.18 & 0.90 & $-2.0$--3.5 \\
            S. American tropical & 13 & 3/5/5 & 0.65--1.00 & 0.90--1.18 & 0.90 & $-2.0$--3.5 \\
            Asian tropical       & 16 & 3/6/7 & 0.65--1.00 & 0.90--1.18 & 0.90 & $-2.0$--4.0 \\
            Mangrove             &  9 & 1/3/5 & 0.55--0.95 & 0.88--1.14 & 0.86 & $-0.8$--1.2 \\
            Savanna woodland     & 14 & 3/5/6 & 0.40--0.70 & 0.82--1.18 & 0.68 & $-1.8$--3.0 \\
            \bottomrule
        \end{tabular*}
\end{table}

\begin{table}[ht]
    \centering
    \caption{
        Species-role pools for the European and North American forest configurations.
    }
    \label{tab:synthforest-species-temperate}
    \small
    \renewcommand{\arraystretch}{1.06}
    \begin{tabularx}{\textwidth}{@{}p{2.8cm}p{1.8cm}>{\raggedright\arraybackslash}X@{}}
        \toprule
        Configuration & Role & Species pool \\
        \midrule
        EU coniferous
        & Dominant
        & Picea abies, Larix decidua, Pinus pinaster \\
        & Companion
        & Taxus baccata, Chamaecyparis lawsoniana, Cedrus brevifolia, Cedrus deodara, Picea obovata \\
        & Rare
        & Sciadopitys verticillata, Podocarpus macrophyllus, Pseudotsuga menziesii, Abies concolor, Pinus ponderosa \\
        \addlinespace[0.35em]

        EU deciduous
        & Dominant
        & Fagus sylvatica, Quercus robur, Fraxinus excelsior \\
        & Companion
        & Acer pseudoplatanus, Betula pendula, Carpinus betulus, Alnus glutinosa, Tilia cordata, Tilia $\times$ europaea, Ulmus minor \\
        & Rare
        & Aesculus hippocastanum, Quercus cerris, Prunus cerasifera, Malus domestica, Juglans regia, Salix babylonica, Robinia pseudoacacia \\
        \addlinespace[0.35em]

        EU mixed
        & Dominant
        & Fagus sylvatica, Quercus robur, Picea abies \\
        & Companion
        & Larix decidua, Pinus pinaster, Betula pendula, Acer pseudoplatanus, Fraxinus excelsior, Alnus glutinosa, Tilia cordata, Tilia $\times$ europaea \\
        & Rare
        & Taxus baccata, Chamaecyparis lawsoniana, Quercus cerris, Prunus cerasifera, Ulmus minor, Juglans regia \\
        \addlinespace[0.35em]

        NA coniferous
        & Dominant
        & Pseudotsuga menziesii, Pinus ponderosa, Pinus jeffreyi \\
        & Companion
        & Abies concolor, Chamaecyparis lawsoniana, Juniperus osteosperma, Picea rubens \\
        & Rare
        & Quercus agrifolia, Populus tremuloides, Heteromeles arbutifolia, Celtis occidentalis \\
        \addlinespace[0.35em]

        NA deciduous
        & Dominant
        & Populus tremuloides, Quercus agrifolia, Celtis occidentalis \\
        & Companion
        & Aesculus californica, Robinia pseudoacacia, Heteromeles arbutifolia, Salix babylonica, Malus domestica \\
        & Rare
        & Juglans regia, Prunus cerasifera, Aesculus hippocastanum, Quercus robur, Sabal palmetto \\
        \addlinespace[0.35em]

        NA mixed
        & Dominant
        & Pseudotsuga menziesii, Populus tremuloides, Pinus ponderosa \\
        & Companion
        & Abies concolor, Pinus jeffreyi, Quercus agrifolia, Celtis occidentalis, Aesculus californica \\
        & Rare
        & Chamaecyparis lawsoniana, Juniperus osteosperma, Robinia pseudoacacia, Heteromeles arbutifolia, Picea rubens, Salix babylonica \\
        \bottomrule
    \end{tabularx}
\end{table}

\begin{table}[h]
    \centering
    \caption{
        Species-role pools for the tropical, mangrove, and savanna woodland configurations.
    }
    \label{tab:synthforest-species-other}
    \small
    \renewcommand{\arraystretch}{1.06}
    \begin{tabularx}{\textwidth}{@{}p{2.8cm}p{1.8cm}>{\raggedright\arraybackslash}X@{}}
        \toprule
        Configuration & Role & Species pool \\
        \midrule
        African tropical
        & Dominant
        & Ceiba pentandra, Borassus flabellifer, Vachellia tortilis \\
        & Companion
        & Cocos nucifera, Phoenix canariensis, Vachellia caven, Musa acuminata, Ficus carica \\
        & Rare
        & Theobroma cacao, Roystonea regia, Areca catechu, Rhapis excelsa, Beaucarnea recurvata, Olea europaea \\
        \addlinespace[0.35em]

        S. American tropical
        & Dominant
        & Bertholletia excelsa, Ceiba pentandra, Theobroma cacao \\
        & Companion
        & Cocos nucifera, Musa acuminata, Ficus carica, Rhizophora mangle, Roystonea regia \\
        & Rare
        & Areca catechu, Rhapis excelsa, Borassus flabellifer, Sabal palmetto, Vachellia caven \\
        \addlinespace[0.35em]

        Asian tropical
        & Dominant
        & Areca catechu, Borassus flabellifer, Cocos nucifera \\
        & Companion
        & Musa acuminata, Bambusa vulgaris, Rhapis excelsa, Podocarpus macrophyllus, Quercus variabilis, Citrus medica \\
        & Rare
        & Citrus $\times$ limon, Prunus serrulata, Larix kaempferi, Sciadopitys verticillata, Cedrus deodara, Theobroma cacao, Roystonea regia \\
        \addlinespace[0.35em]

        Mangrove
        & Dominant
        & Rhizophora mangle \\
        & Companion
        & Cocos nucifera, Sabal palmetto, Roystonea regia \\
        & Rare
        & Ceiba pentandra, Theobroma cacao, Ficus carica, Areca catechu, Borassus flabellifer \\
        \addlinespace[0.35em]

        Savanna woodland
        & Dominant
        & Vachellia tortilis, Vachellia caven, Corymbia aparrerinja \\
        & Companion
        & Juniperus osteosperma, Beaucarnea recurvata, Borassus flabellifer, Phoenix canariensis, Olea europaea \\
        & Rare
        & Sabal palmetto, Heteromeles arbutifolia, Quercus agrifolia, Pinus ponderosa, Celtis occidentalis, Ficus carica \\
        \bottomrule
    \end{tabularx}
\end{table}

\subsection{Task-Specific Data Preparation}
\label{sec:supp_data_preparation}

The generated scene collections are converted into task-specific samples before model training, as summarized in Table~\ref{tab:synthforest-data-preparation}. Splitting is performed at the scene level before tiling so that samples derived from the same rendered scene cannot occur in both training and validation sets. This corresponds to the canopy-height and crown-delineation preparation described in Secs.~5.1 and~5.2 of the main paper.

\begin{table}[ht]
    \centering
    \caption{
        Task-specific preparation of SynthForest scenes used in the reported experiments. Sample counts are approximate realized collections rather than generation targets.
    }
    \label{tab:synthforest-data-preparation}
    \small
    \setlength{\tabcolsep}{4pt}
    \renewcommand{\arraystretch}{1.12}
    \begin{tabularx}{\textwidth}{@{}lcc>{\raggedright\arraybackslash}X>{\raggedright\arraybackslash}Xc@{}}
        \toprule
        Task & Source GSD & Model input & Preparation & Supervision & Split / samples \\
        \midrule
        Crown delineation
        & 5\,cm
        & $992\times992$ px
        & 30\% tile overlap; 10\% for the 75-scene legacy S/M batch; empty tiles retained
        & COCO boxes and visible-crown instance masks
        & 80/20 by scene; $\sim$3.5k tiles \\
        \addlinespace[0.4em]
        Canopy height (Syn-20)
        & 10\,cm
        & $256\times256$ px at 20\,cm
        & Non-overlapping tiles; $2\times$ downsampling using the 90th percentile of positive canopy heights
        & Dense canopy height in metres
        & 80/20 by scene; $\sim$7.5k tiles \\
        \bottomrule
    \end{tabularx}
\end{table}

\newpage

\section{Implementation Details}
\label{sec:supp_impl}

This section provides implementation details complementing the model descriptions in Secs.~4.1--4.3 and the training protocols in Secs.~5.1--5.2 of the main paper. Unless stated otherwise, all reported models use a frozen LVD-1689M DINOv3 ViT-L/16 backbone, AdamW, mixed-precision training, an effective batch size of 4, and seed 42. All reported evaluations use the final training checkpoint.

\subsection{Crown-Detector Architecture}
\label{sec:supp_detector_architecture}

The crown detector in Sec.~4.1 of the main paper uses a frozen DINOv3 ViT-L/16 encoder followed by a 256-channel multiscale feature pyramid and Mask R-CNN prediction heads. Table~\ref{tab:synthforest-maskrcnn-architecture} reports the architecture and inference parameters explicitly configured for the synthetic crown experiments. The detector predicts a single tree category; LoRA adaptation of the backbone is disabled.

\begin{table}[ht]
    \centering
    \caption{
        Mask R-CNN architecture and inference configuration used for the synthetic crown experiments.
    }
    \label{tab:synthforest-maskrcnn-architecture}
    \small
    \renewcommand{\arraystretch}{1.08}
    \begin{tabularx}{\textwidth}{@{}p{3.6cm}>{\raggedright\arraybackslash}X@{}}
        \toprule
        Component & Configuration \\
        \midrule
        Backbone
        & DINOv3 ViT-L/16, LVD-1689M pretraining; frozen during detector training \\
        Backbone embedding
        & 1024 dimensions; $16\times16$ patch size \\
        Feature pyramid
        & 256 output channels at strides 8, 16, and 32 (P8/P16/P32) \\
        Number of classes
        & 1 tree category \\
        Anchor sizes, P8
        & 24, 34, 48\,px \\
        Anchor sizes, P16
        & 68, 96, 136\,px \\
        Anchor sizes, P32
        & 192, 272, 384\,px \\
        Anchor aspect ratios
        & 0.75, 1.0, 1.25 \\
        Box score threshold
        & 0.05 \\
        Box NMS threshold
        & 0.50 \\
        Maximum detections
        & 500 per image \\
        Mask threshold
        & 0.50 \\
        Input normalization
        & Mean $(0.485, 0.456, 0.406)$; standard deviation $(0.229, 0.224, 0.225)$ \\
        Backbone adaptation
        & None; LoRA disabled \\
        \bottomrule
    \end{tabularx}
\end{table}

\subsection{Training Configuration}
\label{sec:supp_training}

Table~\ref{tab:synthforest-training-overview} summarizes the optimization and initialization of the reported canopy-height and crown-delineation models. HF denotes predicted-height fusion and MT Mean Teacher. The corresponding transfer modules and input adaptation are detailed in Sec.~\ref{sec:supp_transfer}.

\begin{table}[ht]
    \centering
    \caption{
        Training configuration for the reported models. LR denotes the peak task-head learning rate.
    }
    \label{tab:synthforest-training-overview}
    \small
    \setlength{\tabcolsep}{4pt}
    \renewcommand{\arraystretch}{1.08}
    \begin{tabularx}{\textwidth}{@{}l>{\raggedright\arraybackslash}Xcc>{\raggedright\arraybackslash}X@{}}
        \toprule
        Regime & Supervision / initialization & Updates & LR & Main distinction \\
        \midrule
        Syn-20
        & Synthetic RGB--height pairs; new DPT head
        & 15,000
        & $5.95\times10^{-5}$
        & 20\,cm, $256^2$ input; Smooth L1 \\
        \midrule
        Synthetic crowns
        & Synthetic boxes and masks; new Mask R-CNN head
        & 8,000
        & $1.4\times10^{-4}$
        & RGB-only baseline \\
        +HF
        & Synthetic annotations; initialized as crown detector
        & 8,000
        & $1.0\times10^{-4}$
        & Frozen Syn-20 height fusion \\
        +MT
        & Synthetic RGB checkpoint; unlabeled BAMForests/SelvaMask
        & 8,000
        & $5.0\times10^{-5}$
        & Mean Teacher adaptation \\
        +HF+MT
        & HF checkpoint; unlabeled BAMForests/SelvaMask
        & 8,000
        & $5.0\times10^{-5}$
        & Combined HF and MT \\
        \midrule
        Real-only
        & Labeled real-data fraction; new Mask R-CNN head
        & 6,500
        & $1.0\times10^{-4}$
        & Training from real labels only \\
        Synth-init
        & Labeled real-data fraction; final HF+MT initialization
        & 6,500
        & $1.0\times10^{-4}$
        & HF retained during fine-tuning \\
        \bottomrule
    \end{tabularx}
\end{table}

For the label-efficiency experiments in Sec.~5.2 of the main paper, real training data are subsampled at 1, 5, 10, 15, 20, 25, 50, 75, and 100\%. Fractions are sampled independently within BAMForests and SelvaMask using seed 42, including before merging the two datasets in the combined setting. Each fraction uses the same 6,500-update budget.

\subsection{Transfer, Adaptation, and Augmentation}
\label{sec:supp_transfer}

The synthetic-to-real experiments combine task-specific augmentation with appearance adaptation from unlabeled real imagery. Table~\ref{tab:synthforest-input-adaptation} summarizes the transformations affecting the input distribution, while Table~\ref{tab:synthforest-transfer-modules} gives the configuration of HF and MT introduced in Secs.~4.2--4.3 of the main paper. HM, PDA, and FDA denote histogram matching, pixel-distribution adaptation, and Fourier-domain adaptation, respectively.

\begin{table}[th]
    \centering
    \caption{
        Input augmentation and appearance adaptation used by the reported training regimes.
    }
    \label{tab:synthforest-input-adaptation}
    \small
    \renewcommand{\arraystretch}{1.08}
    \begin{tabularx}{\textwidth}{@{}l>{\raggedright\arraybackslash}X>{\raggedright\arraybackslash}X@{}}
        \toprule
        Regime & Geometric / appearance augmentation & Real-reference adaptation \\
        \midrule
        Syn-20
        & Fixed $256^2$ support; horizontal/vertical flips; rotations up to $\pm30^\circ$; photometric perturbations, blur, noise, and JPEG compression
        & HM/PDA/FDA with $p=0.6$; up to 1,200 unlabeled images from France, NEON, S\~ao Paulo, and Shizuoka \\
        Synthetic crowns
        & Short-side resize over 512--992\,px; 384--992\,px random crop ($p=0.5$); horizontal/vertical flips; rotations up to $\pm30^\circ$; photometric and resolution perturbations
        & HM/PDA with $p=0.6$; up to 1,200 unlabeled real crown-image references \\
        Real-only
        & Crown-training augmentation
        & HM/PDA enabled \\
        Synth-init
        & Crown-training augmentation
        & HM/PDA enabled \\
        \bottomrule
    \end{tabularx}
\end{table}

No target annotations are used by HM, PDA, or FDA; only real RGB imagery enters the appearance-adaptation transforms.

\begin{table}[h]
    \centering
    \caption{
        Configuration of predicted-height fusion (HF) and Mean Teacher (MT).
    }
    \label{tab:synthforest-transfer-modules}
    \small
    \renewcommand{\arraystretch}{1.08}
    \begin{tabularx}{\textwidth}{@{}l>{\raggedright\arraybackslash}p{4.0cm}>{\raggedright\arraybackslash}X@{}}
        \toprule
        Module & Parameter & Value \\
        \midrule
        HF & Height estimator & Frozen Syn-20 \\
        & Height input GSD & RGB resampled from 5 to 20\,cm \\
        & Detector alignment & Prediction resampled back to 5\,cm \\
        & Height normalization & Clipped to 0--60\,m; standardized by 30\,m \\
        & Height encoder & 64 hidden channels \\
        & Fusion levels & P8 and P16 \\
        & Initial residual scale & 0.1 \\
        \midrule
        MT & EMA decay & 0.999 \\
        & Unsupervised weight & 0.1 $\rightarrow$ 0.8 over first 10\% of adaptation \\
        & Score threshold & 0.55 \\
        & NMS threshold & 0.45 \\
        & Minimum box side & 16\,px \\
        & Minimum box area & 250\,px$^2$ \\
        & Maximum pseudo-labels & 200 per image \\
        \bottomrule
    \end{tabularx}
\end{table}

\newpage
\section{Additional Experimental Results}
\label{sec:supp_results}

\subsection{Full Label-Efficiency Results}
\label{sec:supp_finetuning}

Table~\ref{tab:synthforest-finetuning-results} provides the numerical results underlying Fig.~6 and the label-efficiency analysis in Sec.~6 of the main paper. At each labeled-data fraction, Synth-init denotes fine-tuning from the final SynthForest HF+MT model, while Real-only uses the same labeled subset without synthetic initialization. Results are reported both on the fine-tuning domain(s) and on the remaining held-out crown benchmarks.

\begin{table}[ht]
    \centering
    \caption{
        Full labeled real-data fine-tuning results underlying Fig.~6. In and Out denote in-domain and out-of-domain bounding-box mAP, respectively. Each entry represents one run.
    }
    \label{tab:synthforest-finetuning-results}
    \small
    \setlength{\tabcolsep}{4pt}
    \renewcommand{\arraystretch}{1.05}
        \begin{tabular*}{\textwidth}{@{\extracolsep{\fill}}r*{12}{c}@{}}
            \toprule
            & \multicolumn{4}{c}{BAMForests}
            & \multicolumn{4}{c}{BAMForests + SelvaMask}
            & \multicolumn{4}{c}{SelvaMask} \\
            \cmidrule(lr){2-5}
            \cmidrule(lr){6-9}
            \cmidrule(lr){10-13}
            & \multicolumn{2}{c}{Synth-init}
            & \multicolumn{2}{c}{Real-only}
            & \multicolumn{2}{c}{Synth-init}
            & \multicolumn{2}{c}{Real-only}
            & \multicolumn{2}{c}{Synth-init}
            & \multicolumn{2}{c}{Real-only} \\
            \cmidrule(lr){2-3}
            \cmidrule(lr){4-5}
            \cmidrule(lr){6-7}
            \cmidrule(lr){8-9}
            \cmidrule(lr){10-11}
            \cmidrule(lr){12-13}
            Real data
            & In & Out
            & In & Out
            & In & Out
            & In & Out
            & In & Out
            & In & Out \\
            \midrule
            1\%   & 0.253 & 0.149 & 0.230 & 0.124 & 0.200 & 0.172 & 0.178 & 0.146 & 0.123 & 0.134 & 0.100 & 0.082 \\
            5\%   & 0.294 & 0.187 & 0.279 & 0.147 & 0.224 & 0.181 & 0.213 & 0.168 & 0.162 & 0.166 & 0.143 & 0.118 \\
            10\%  & 0.303 & 0.183 & 0.296 & 0.168 & 0.242 & 0.195 & 0.223 & 0.183 & 0.173 & 0.155 & 0.156 & 0.115 \\
            15\%  & 0.314 & 0.184 & 0.305 & 0.180 & 0.246 & 0.202 & 0.226 & 0.180 & 0.170 & 0.157 & 0.157 & 0.124 \\
            20\%  & 0.320 & 0.184 & 0.311 & 0.183 & 0.248 & 0.202 & 0.227 & 0.187 & 0.171 & 0.155 & 0.170 & 0.115 \\
            25\%  & 0.323 & 0.184 & 0.311 & 0.186 & 0.247 & 0.204 & 0.227 & 0.188 & 0.181 & 0.137 & 0.175 & 0.118 \\
            50\%  & 0.328 & 0.189 & 0.317 & 0.186 & 0.250 & 0.208 & 0.228 & 0.193 & 0.194 & 0.156 & 0.183 & 0.135 \\
            75\%  & 0.328 & 0.188 & 0.315 & 0.187 & 0.251 & 0.212 & 0.231 & 0.194 & 0.190 & 0.159 & 0.185 & 0.127 \\
            100\% & 0.329 & 0.192 & 0.317 & 0.187 & 0.250 & 0.211 & 0.229 & 0.191 & 0.189 & 0.145 & 0.186 & 0.133 \\
            \bottomrule
        \end{tabular*}
\end{table}


\newpage
\section{Additional Qualitative Results}
\label{sec:supp_qualitative}

This section complements the qualitative examples in Figs.~4--5 and the transfer results in Sec.~6 of the main paper. We provide representative predictions across all four canopy-height and eight crown-delineation benchmarks, illustrating performance under substantial variation in forest structure, geographic domain, and image resolution.

\subsection{Canopy-Height Estimation}
\label{sec:supp_qualitative_height}

\begin{figure}[ht]
    \centering
    \includegraphics[
        width=\textwidth,
        height=0.73\textheight,
        keepaspectratio
    ]{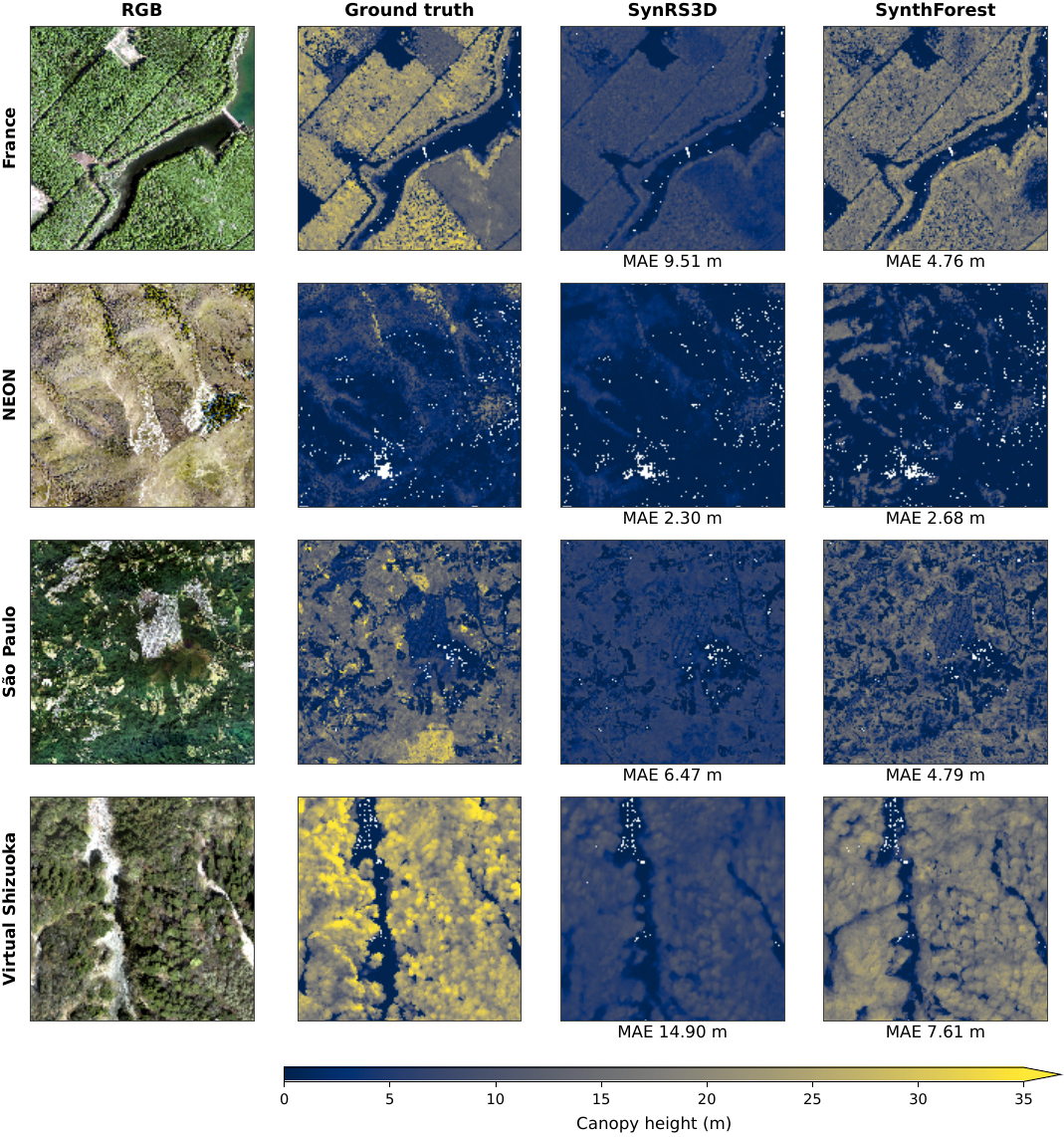}
    \caption{
        \textbf{Qualitative canopy-height results across all real-world benchmarks.}
        Each row shows RGB input, reference canopy height, SynRS3D prediction, and SynthForest prediction for France, NEON, S\~ao Paulo, and Virtual Shizuoka. Reported MAE values correspond to the displayed examples. Heights are in metres and share the color scale shown at the bottom.
    }
    \label{fig:supp_height_all}
\end{figure}

Figure~\ref{fig:supp_height_all} compares SynthForest with the SynRS3D-based model~\cite{song2024synrs3d} across all four canopy-height benchmarks. The examples show transfer across temperate, tropical, and structurally heterogeneous forests, including domains that differ substantially from the synthetic training distribution.

\clearpage

\subsection{Tree-Crown Delineation}
\label{sec:supp_qualitative_crowns}

\begin{figure}[ht]
    \centering
    \includegraphics[
        width=\textwidth,
        height=0.82\textheight,
        keepaspectratio
    ]{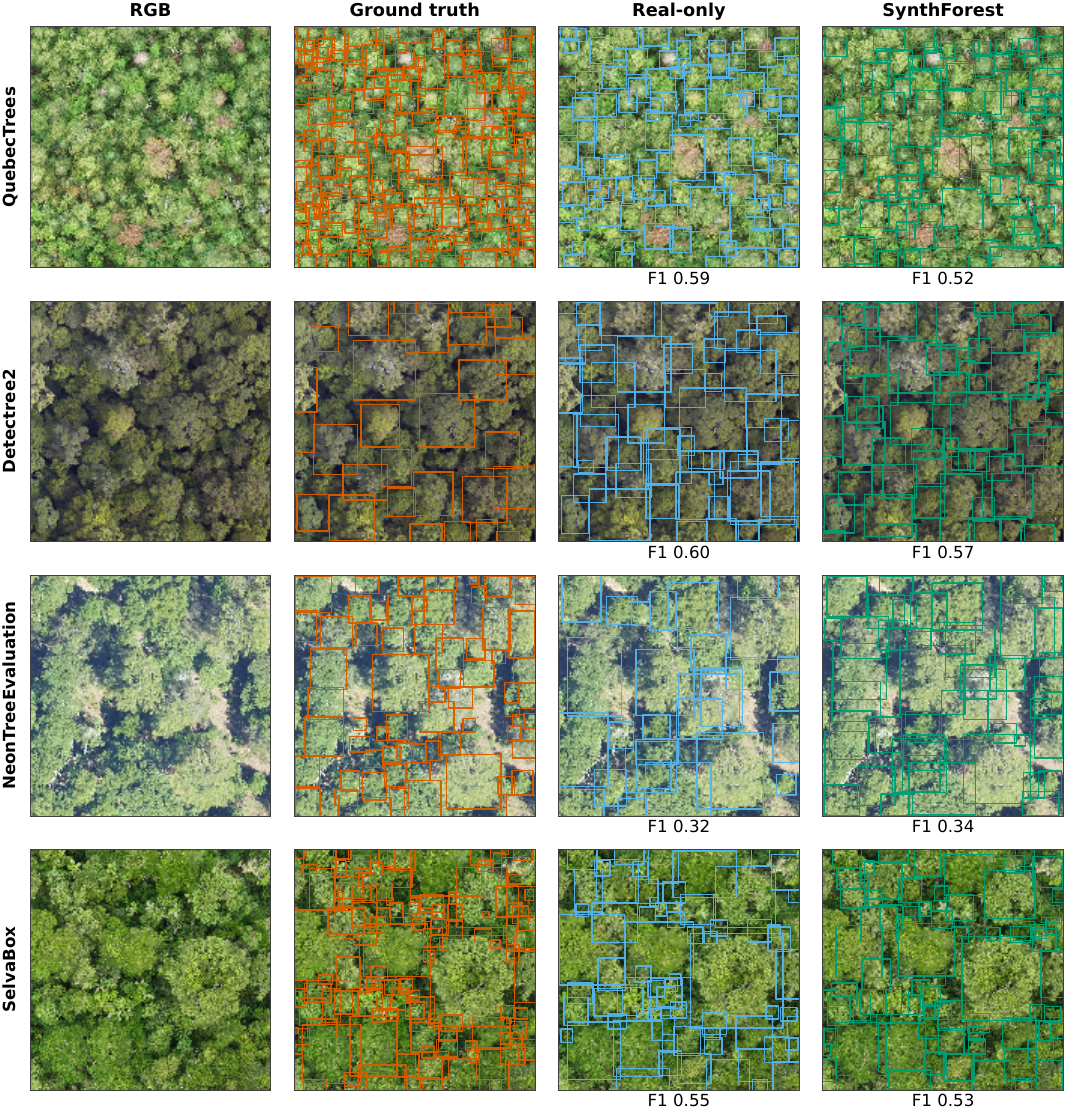}
    \caption{
        \textbf{Qualitative tree-crown delineation results, Part I.}
        Each row shows RGB input, ground-truth crowns, real-only predictions, and SynthForest predictions for QuebecTrees, Detectree2, NeonTreeEvaluation, and SelvaBox. Reported F1 values correspond to the displayed examples.
    }
    \label{fig:supp_crown_all_1}
\end{figure}

\begin{figure}[ht]
    \centering
    \includegraphics[
        width=\textwidth,
        height=0.82\textheight,
        keepaspectratio
    ]{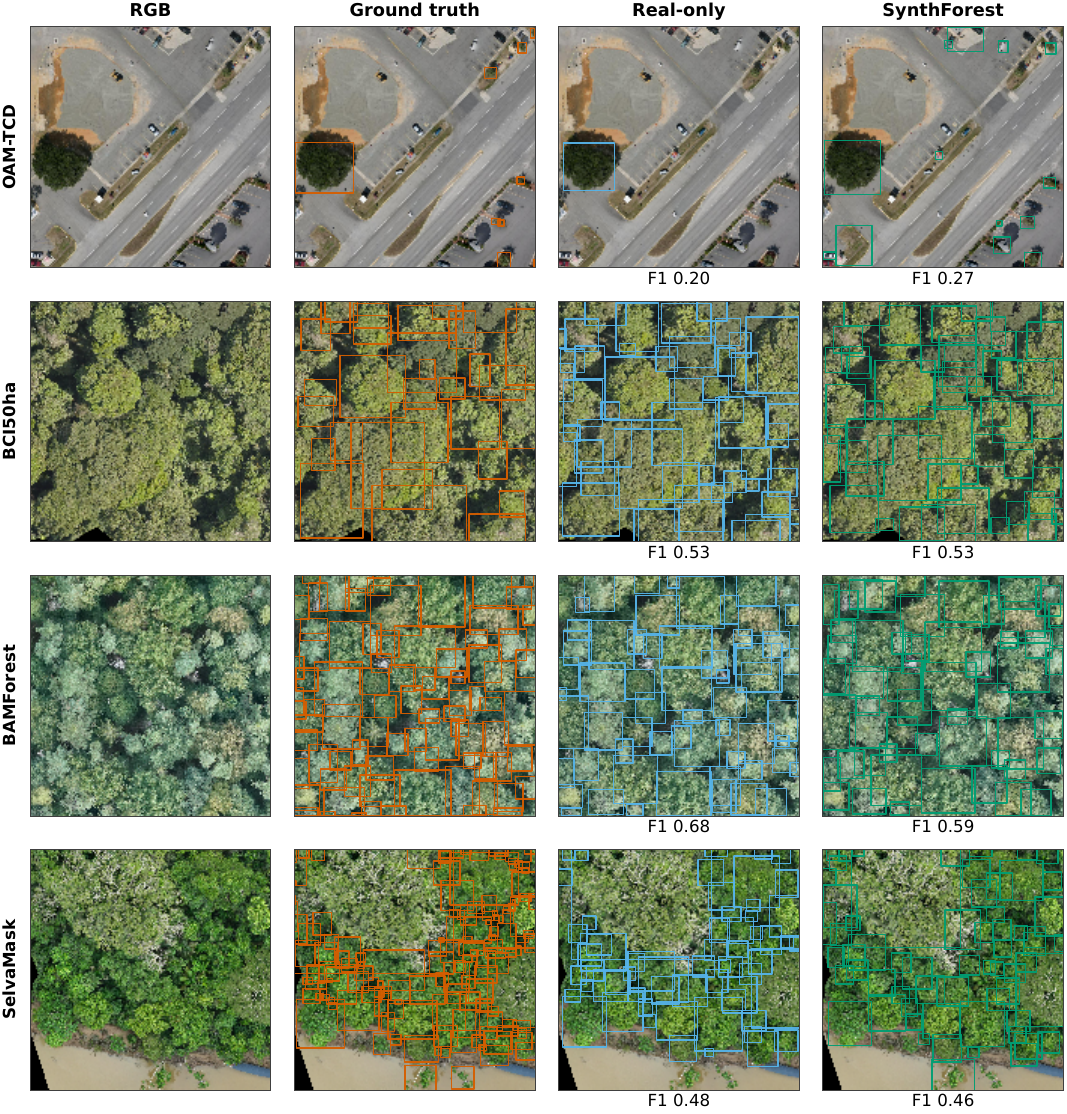}
    \caption{
        \textbf{Qualitative tree-crown delineation results, Part II.}
        Each row shows RGB input, ground-truth crowns, real-only predictions, and SynthForest predictions for OAM-TCD, BCI50ha, BAMForests, and SelvaMask. Reported F1 values correspond to the displayed examples.
    }
    \label{fig:supp_crown_all_2}
\end{figure}

Figures~\ref{fig:supp_crown_all_1}--\ref{fig:supp_crown_all_2} extend the qualitative crown examples in Fig.~5 of the main paper to all eight benchmarks. Predictions from the SynthForest-based model are compared with the strongest real-supervised baseline, trained jointly on BAMForests and SelvaMask, across variation in canopy density, annotation scope, spatial resolution, and forest type. For visualization, predicted instance masks are converted to their corresponding bounding boxes.

